\documentclass[letterpaper]{article}
\usepackage{aaai2027}
\usepackage[hyphens]{url}
\usepackage{graphicx}
\usepackage{natbib}
\usepackage{caption}
\usepackage{algorithm}
\usepackage{algorithmic}
\usepackage{newfloat}
\usepackage{listings}
\DeclareCaptionStyle{ruled}{labelfont=normalfont,labelsep=colon,strut=off}
\floatstyle{ruled}
\newfloat{listing}{tb}{lst}{}
\floatname{listing}{Listing}
\usepackage{booktabs}
\usepackage{colortbl}
\usepackage{amssymb}
\usepackage{amsmath}
\usepackage{enumitem}

\title{Beyond the Gate: Contribution-Aware Expert Skipping for MoE LLMs}
\author{
    Zeliang Zong\textsuperscript{\rm 1}\equalcontrib,
    Kai Zhang\textsuperscript{\rm 2,1}\equalcontrib,
    Xin Fang\textsuperscript{\rm 1},
    Qi Zhao\textsuperscript{\rm 3},
    Yuchao Xu\textsuperscript{\rm 3},\\
    Lixing Shen\textsuperscript{\rm 1},
    Bo Huang\textsuperscript{\rm 1},
    Wenming Tan\textsuperscript{\rm 1},
    Ye Ren\textsuperscript{\rm 1},
    Wenqi Ren\textsuperscript{\rm 1}\corresponding,
    Jilin Hu\textsuperscript{\rm 2}
}
\affiliations{
    \textsuperscript{\rm 1}Hikvision Research Institute, No. 555 Qianmo Road, Binjiang District, Hangzhou 310051, China\\
    \textsuperscript{\rm 2}School of Data Science and Engineering, East China Normal University, 3663 Zhongshan N. Rd., Shanghai 200062, China\\
    \textsuperscript{\rm 3}College of Computer Science and Technology, Zhejiang University, No. 866 Yuhangtang Road, Hangzhou 310058, China\\
    \{zongzeliang, zhangkai23, renwenqi\}@hikvision.com
}

\begin{document}
\maketitle
\begin{abstract}
    Mixture-of-Experts (MoE) models offer substantial computational efficiency via sparse activation, but suffer from systematic over-activation. Although fixed Top-K routing imposes a uniform compute budget, the predetermined K is often over-provisioned, leaving several selected experts to contribute negligibly to the final output. Existing training-free methods decide which experts to drop predominantly from the router's gating scores. We argue this signal is insufficient on its own: these scores are optimized for load balancing and stability, not to reflect how much each expert actually contributes to the output. A more faithful criterion is the marginal change in the output induced by skipping an expert, yet this quantity appears intractable, as it depends on the very expert output we seek to avoid computing. We propose CASE (Contribution-Aware Skipping of Experts), a plug-and-play method that estimates this marginal effect via a lightweight local approximation around the layer output. The estimator uses only quantities already available in the forward pass together with a lightweight surrogate for the expert evaluation. It yields an accurate per-activated-expert importance ranking while adding about 2\% of Full-$K$ expert-projection FLOPs, and is realized as a fused Triton kernel with negligible overhead. Requiring no training, calibration, or model modification, CASE skips 50\% of exact expert evaluations across 10 math, code, and reasoning benchmarks while retaining 99\% of full-model accuracy on most models, delivering up to 1.5x end-to-end throughput speedup.
\end{abstract}

% BEGIN sec_introduction.tex
\section{Introduction}

The Mixture-of-Experts (MoE) architecture is widely used to scale large
language models (LLMs) because Top-$K$ sparse activation
decouples model capacity from inference-time
computation~\citep{shazeer,lepikhin}. This advantage has led many recent
frontier models to adopt MoE backbones~\citep{qwen3,deepseekv4,gemma}.
However, the inference cost of an MoE model depends critically on $K$.
Each token activates $K$ experts, and during memory-bound decoding, their
weights must be fetched from HBM before the token can be produced. Thus, for a
fixed model and inference setup, $K$ is a primary determinant of per-token
expert computation and memory traffic.

\begin{figure}[t]
	\centering
	\includegraphics[width=\linewidth]{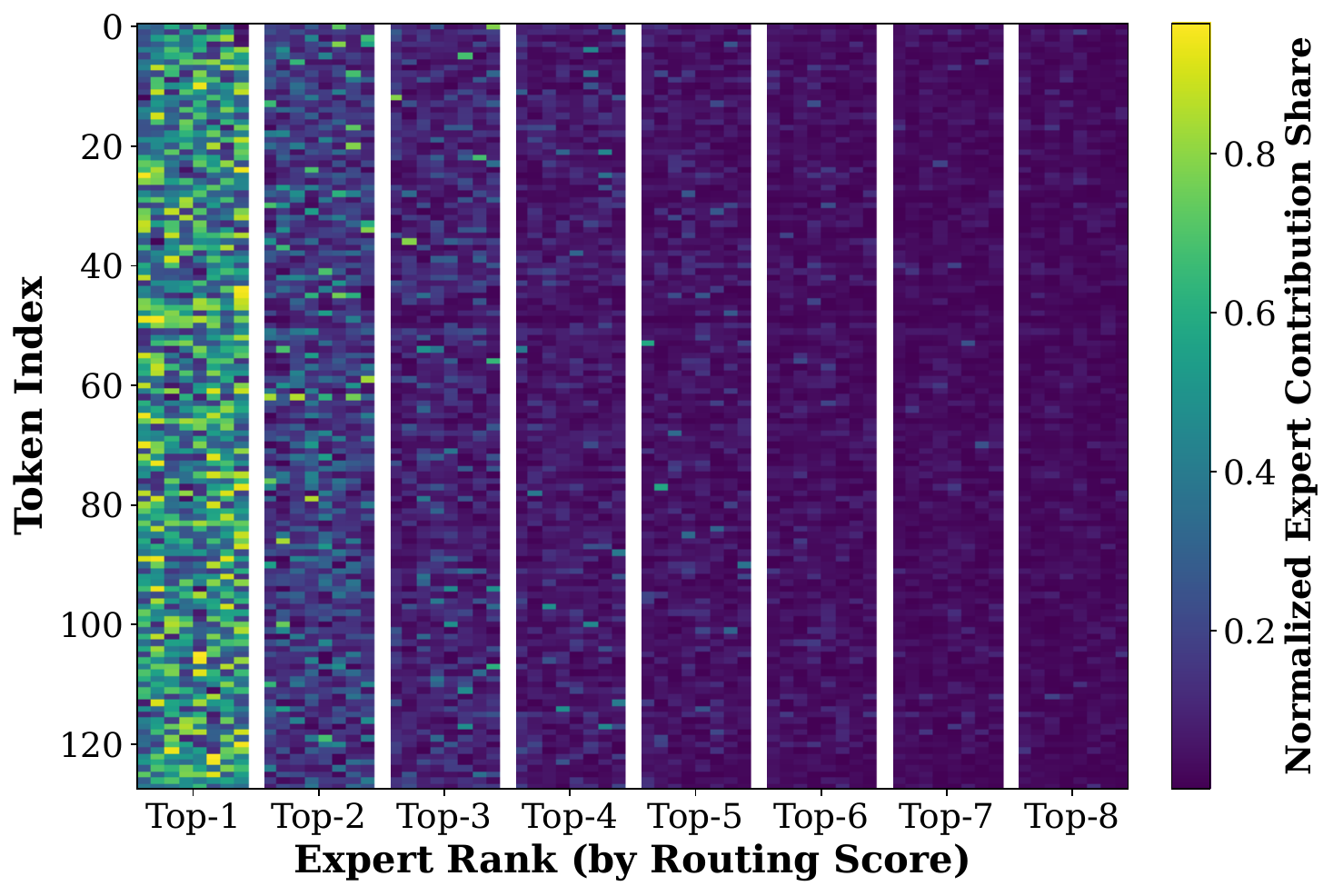}
	\caption{Per-token normalized expert contribution share at layer 20 of Qwen3.5-35B-A3B (128 tokens across 8 batches). An expert's contribution is the mean squared error its removal induces in the layer output, normalized per token to sum to one across the eight selected experts. Experts are grouped by routing-score rank within each token (Top-1 = highest, Top-8 = lowest among selected). Bright cells, i.e., large contributions, appear across all ranks, indicating that gating rank is an imperfect proxy for expert contribution.}
	\label{fig:loss_share_heatmap}
\end{figure}

The same expert budget is assigned uniformly to every token. Although a larger
$K$ can stabilize routing and provide accuracy headroom during
training~\citep{shazeer}, several selected experts may contribute little at
inference, creating an opportunity to reduce exact expert evaluation and
weight traffic~\citep{naee,adamoe}. Realizing this saving without sacrificing
accuracy therefore requires answering a token-specific question:
\textbf{which of the selected experts are truly expendable?}

Simply lowering $K$ globally does not answer this question: it retains the
router's top-$K'$ experts for every token. Although doing so reduces expert
evaluations, it assumes that routing rank faithfully reflects contribution to
the current token's output. The inference rule must instead identify and
preserve the selected experts that carry the token-specific output signal.

Existing training-free methods read this decision off the router. Because
gating scores already rank the selected experts and cost nothing extra, the
natural rule keeps the highest-scoring experts and skips the
lowest~\citep{naee,mcmoe,modes}. The rule is convenient, but it assumes that lower gating scores correspond to smaller output contributions. Router training instead promotes balanced expert usage and stable optimization~\citep{fedus2022switch,wang2024auxloss}, so gating scores do not directly measure each expert's contribution to the layer output. Figure~\ref{fig:loss_share_heatmap} illustrates this mismatch. At layer $20$ of Qwen3.5-35B-A3B~\citep{qwen3.5}, we plot each selected
expert's normalized share of the layer's output contribution, grouped by the expert's
gating rank within its token. If rank tracked importance, the contribution would
concentrate in the top-ranked columns. Instead, the pattern is fragmented: bright patches
indicating large contributions appear across all eight columns, including the lowest-ranked expert
(Top-8). As a result, gating-based skipping may retain experts with small output
contributions because of their high router scores while pruning experts with large
contributions. The dispersion also varies across tokens, so no routing rank is consistently negligible. Expert skipping must therefore be conditioned on each token and evaluated in output space. Under a fixed $K'$ budget, CASE selects experts according to their within-token contribution ordering.

A more faithful importance criterion is to directly measure the marginal effect of
skipping an expert on the output. This criterion, however, is difficult to obtain in
practice for two reasons. First, the effect depends on the very expert output we are
trying to avoid computing: obtaining it exactly would execute the computation
we intended to skip. Second, expert effects are coupled because the skipped set
jointly alters the layer output. The resulting objective is a cardinality-constrained
subset selection problem: for the common setting $K\!=\!8,K'\!=\!4$, it has
$\binom{8}{4}\!=\!70$ candidates per token and layer. Exact optimization is
therefore infeasible on the inference critical path. A usable criterion must
avoid both costs: it must estimate contribution before full expert outputs are
materialized and replace subset search with a per-expert ranking whose cost
scales linearly with $K$.

We propose \emph{Contribution-Aware Skipping of Experts} (\textbf{CASE}), a
two-step method designed around these requirements. First, CASE relaxes subset
selection to a separable per-expert criterion: the single-expert removal error,
which is the \emph{exact} diagonal term of the distortion objective. This avoids
  enumerating subsets. Cross-expert interactions remain explicit through a
  conditional distortion guarantee (App.~A.9),
  whose induced keep/skip ordering
  we test layer by layer.
The diagonal term still depends on the expert output that skipping is meant to
avoid. The second step therefore estimates that output with a lightweight linear
surrogate, such as an outlier-channel projection, using forward-pass quantities
and frozen model weights. The resulting closed-form score ranks the experts
routed to each token, and CASE skips those with the smallest estimated
contributions. This decomposition also yields a testable chain: layer-wise
ordering tests the diagonal relaxation, downstream accuracy tests the induced
skip decisions, and end-to-end throughput measures the net systems benefit.
Estimating all $K$ routed experts adds about $2\%$ of the layer's full
expert-projection FLOPs. The procedure requires no training, calibration, or
model modification.

Our contributions are:
\begin{itemize}
  \item We identify a mismatch in training-free expert skipping:
  gating scores, optimized for load balancing and stability, are an imperfect ranking
  of per-expert importance. Distortion-based importance addresses this, but prior work applies it
  only offline as a single corpus-averaged ranking; we argue instead for each expert's marginal
  contribution to the layer output as a \emph{per-token} criterion that skipping should minimize.
  \item We cast per-token expert selection as distortion minimization under a
  fixed cardinality and analyze its diagonal relaxation, including a conditional
  bound on the induced distortion. An outlier-channel estimator and a fused
  Triton kernel make this criterion practical at inference time.
  \item Across five MoE models and 10 math, code, and reasoning benchmarks,
  CASE skips $50\%$ of exact expert evaluations, with an estimator that adds
  about $2\%$ of Full-$K$ expert-projection FLOPs, and retains
  98.8--99.7\% of the full-model category averages on the four larger models,
  and achieves up to a $1.5\times$ throughput speedup.
\end{itemize}

% END sec_introduction.tex

% BEGIN sec_related_work.tex
\section{Related Work}

\subsection{Mixture-of-Experts and Expert Importance}

LLM acceleration compresses dense computation through quantization, low-rank
approximation, and sparsification~\citep{shmqplus,sslc,sparselight,lee2026survey}.
MoE replaces dense feed-forward layers with parallel experts and activates only a subset
per token, decoupling parameter count from per-token computation~\citep{shazeer,lepikhin}.
This design underpins Mixtral~\citep{jiang2024mixtral}, Qwen3~\citep{qwen3}, and
DeepSeek~\citep{deepseekv4}. Most models use fixed Top-$K$
routing~\citep{fedus2022switch,deepseekmoe}, although many activated experts are
redundant and contribute little to the output~\citep{naee, adak}. Reducing the active set
at inference is therefore a direct acceleration path.

Deciding which experts to skip requires a reliable importance measure. Existing criteria fall into three categories. Frequency-based methods retain experts that are most often activated over a calibration corpus or downstream task~\citep{msmoe,seermoe}. Routing-based methods combine activation frequency with routing signals such as gating mass~\citep{expertsholistic,koishekenov}. Distortion-based methods follow classical network pruning~\citep{obs,SparseGPT}
and score the layer-output error caused by removing an
expert~\citep{eep,moei2,camera}. Recent scoring criteria further combine
router gate values with expert-output magnitudes~\citep{reap,step}. Yet their corpus-level estimates produce static rankings that cannot capture the expert needs of individual tokens at inference time.

\subsection{Dynamic Expert Skipping}

Dynamic expert skipping preserves the full model while activating fewer experts per
token~\citep{naee, adak}. Training-time approaches learn non-uniform activation by
modifying the router, including the zero-computation experts of MoE++~\citep{moepp} and
Top-Any gating in DynMoE~\citep{dynamicmoe}. They co-optimize routing and sparsity but
require costly retraining and alter the routing distribution and expert specialization,
limiting their use for released models. Training-free approaches instead truncate a
frozen router. NAEE~\citep{naee} thresholds the ratio between top- and lower-ranked
routing weights, MC-MoE~\citep{mcmoe} protects critical tokens, and other methods use
gating mass~\citep{fastmmoe,xmoe,gemoe} or layer
importance~\citep{hookmoe,modes}. Yet these methods still rely mainly on routing scores
optimized for routing stability and load balancing rather than output quality, so the
scores may not reflect an expert's actual contribution.

% END sec_related_work.tex

% BEGIN sec_methodology.tex
\section{Methodology}
\label{sec:method}

\begin{figure}[t]
    \centering
    \includegraphics[width=\linewidth]{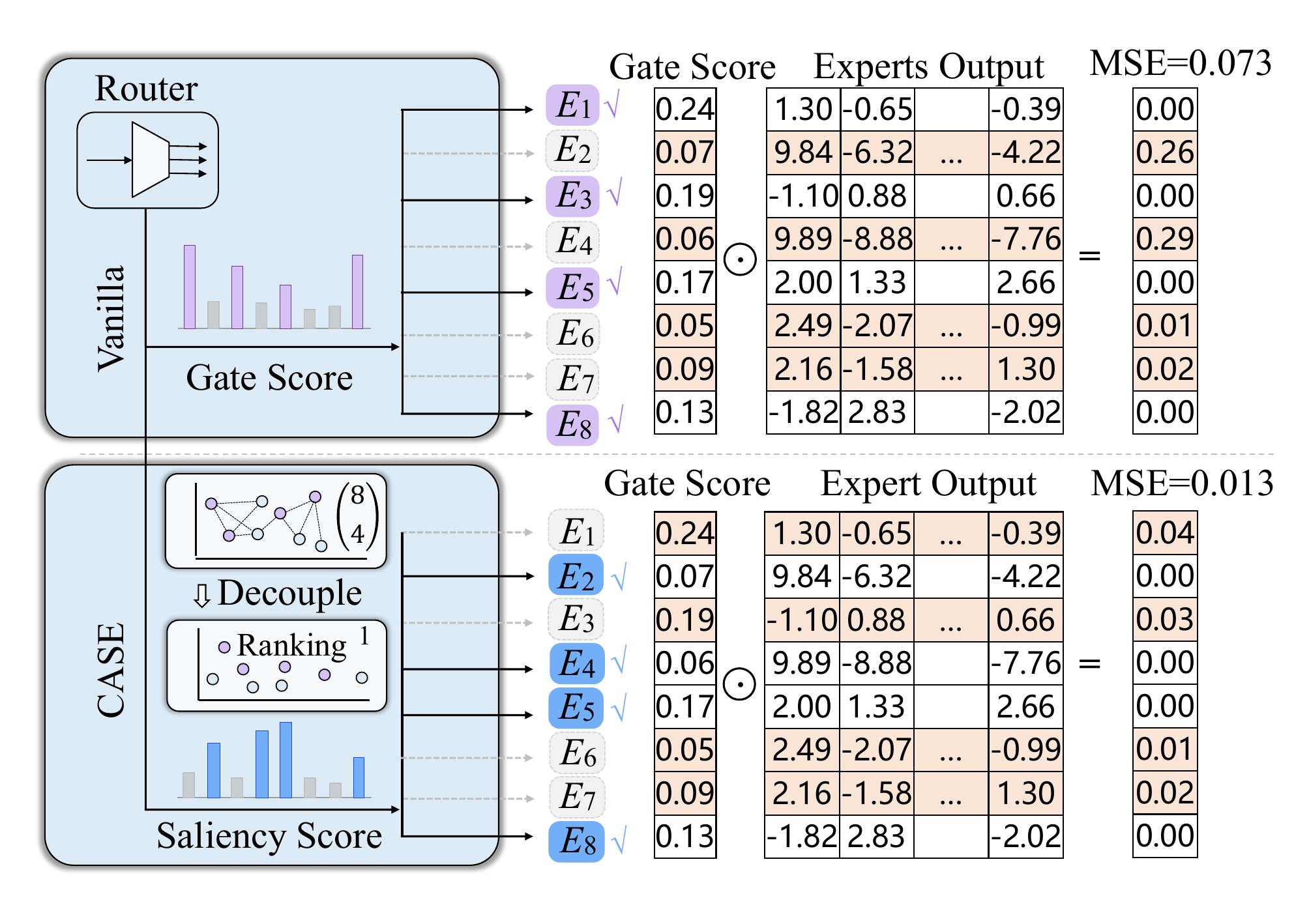}
    \caption{Score-based selection (top) can skip strongly contributing experts because it uses only router scores. CASE (bottom) retains experts with larger estimated contributions, reducing output MSE from 0.073 to 0.013 in this example.}
    \label{fig:overview}
\end{figure}

Our goal is to identify and skip, for each input token, the experts that contribute least to the MoE layer output among its top-$K$ routed experts. As Figure~\ref{fig:overview} illustrates, score-based selection may skip experts that contribute strongly to the output, whereas CASE ranks experts by their estimated output contribution and retains those with larger contributions.

\subsection{Problem Formulation} \label{sec:problem} 
Consider a standard MoE layer. For an input token with hidden state $\mathbf{x}\in\mathbb{R}^{1\times d}$, the router computes gating scores and selects the top-$K$ experts. Let $\mathcal{S}$ ($|\mathcal{S}|=K$) be their indices. The layer output is 
\begin{equation} 
\mathbf{y}=\sum_{i\in\mathcal{S}} g_i\,E_i(\mathbf{x}), \label{eq:moe_output} 
\end{equation} 
where $g_i\geq0$ is the gating weight of expert $i$ and $E_i(\cdot)$ is its transformation. We adopt the standard GLU expert. Writing the intermediate activation as 
\begin{equation} 
\mathbf{h}_i(\mathbf{x})\;=\;\sigma\!\big(\mathbf{x}\mathbf{W}^{(i)}_{g}\big)\odot \big(\mathbf{x}\mathbf{W}^{(i)}_{u}\big)\ \in\ \mathbb{R}^{1\times d_f}, 
\end{equation} 
each activated expert reduces to a \emph{linear} read-out $E_i(\mathbf{x})=\mathbf{h}_i(\mathbf{x})\,\mathbf{W}^{(i)}_{d}$, so that $\mathbf{y}=\sum_{i\in\mathcal{S}}\mathbf{v}_i$ with the per-expert contribution vector 
\begin{equation} 
\mathbf{v}_i\;:=\;g_i\,E_i(\mathbf{x})\;=\;g_i\,\mathbf{h}_i(\mathbf{x})\,\mathbf{W}^{(i)}_{d} \ \in\ \mathbb{R}^{1\times d}. \label{eq:contrib} 
\end{equation} 
The gates $\{g_i\}$ provide per-expert scales, so we keep them \emph{frozen} and do \emph{not} renormalize over the retained subset. Renormalization rescales every survivor and empirically incurs a large quality drop (App.~A.6). Our objective is, for each token, to retain a subset $\mathcal{S}'\subseteq\mathcal{S}$ ($|\mathcal{S}'|=K'$) and skip $\mathcal{D}=\mathcal{S}\setminus\mathcal{S}'$ while controlling the induced change in the downstream loss.
Following layer-wise pruning and quantization (OBS~\citep{obs}, GPTQ~\citep{gptq}, SparseGPT~\citep{SparseGPT}), we use layer-output distortion as a surrogate. Under the local smoothness conditions derived in App.~A.9, $|\Delta\mathcal{L}|\leq G_l\sqrt{\delta}+\frac{\beta_l}{2}\delta$. Thus, minimizing $\delta$ directly controls a local upper bound on the downstream loss change:
\begin{equation} 
\min_{\mathcal{D}\subseteq\mathcal{S},\,|\mathcal{D}|=K-K'}\ \delta(\mathcal{D}), \qquad \delta(\mathcal{D})\;=\;\Big\|\sum_{i\in\mathcal{D}} \mathbf{v}_i\Big\|_2^2 . \label{eq:distortion} 
\end{equation} 

\paragraph{Combinatorial cost of the selection.} \label{sec:hardness}
Let $\mathbf{b}\in\{0,1\}^{K}$ be the indicator of $\mathcal{D}$ and $\mathbf{G}$ the (PSD) Gram matrix $G_{ij}=\langle \mathbf{v}_i,\mathbf{v}_j\rangle$. Expanding Eq.~\eqref{eq:distortion},
\begin{equation} 
	\delta(\mathcal{D})=\underbrace{\sum_{i\in\mathcal{D}}\|\mathbf{v}_i\|_2^2}_{\text{separable}} +\underbrace{\sum_{\substack{i,j\in\mathcal{D},\, i\neq j}}\langle \mathbf{v}_i,\mathbf{v}_j\rangle}_{\text{cross-expert interference}} =\ \mathbf{b}^{\top}\mathbf{G}\,\mathbf{b}. \label{eq:bqp} 
\end{equation}
    
The first sum is separable across experts, whereas the second consists of off-diagonal terms that capture cross-expert interference. These terms couple the choice of experts: two individually small contributions may reinforce or cancel, so the optimum is \emph{not} obtained by discarding experts independently. Minimizing Eq.~\eqref{eq:bqp} under a cardinality constraint is a cardinality-constrained Boolean Quadratic Program (NP-hard in general~\citep{shitov2017}). The immediate obstacle at inference, however, is not asymptotic hardness but sheer per-token cost: the common setting $K\!=\!8,K'\!=\!4$ already yields $\binom{8}{4}\!=\!70$ candidate subsets, each requiring the expert outputs we are trying to avoid, and this evaluation must be repeated for every token at every layer. Exhaustive or iterative optimization is therefore inadmissible on the inference critical path, and we resort to a closed-form approximation.

\subsection{From the Joint Objective to a Closed-Form Saliency} \label{sec:greedy}
We replace the coupled objective in Eq.~\eqref{eq:bqp} by its separable marginal component. Dropping a single expert $i$ perturbs the layer output by exactly $\mathbf{v}_i$, giving
\begin{equation}
\delta(\{i\})\;=\;s_i^2,\qquad
s_i\;=\;g_i\,\big\|\mathbf{h}_i(\mathbf{x})\,\mathbf{W}^{(i)}_{d}\big\|_2,
\label{eq:saliency}
\end{equation}
so $s_i^2$ is the $i$-th diagonal entry of $\mathbf{G}$. Keeping the top-$K'$ by $s_i$ minimizes this separable term in $O(K\log K)$. App.~A.9 gives a conditional $(1+\rho_m)/(1-\rho_m)$ bound relative to the joint optimum when the normalized cross-expert coherence $\rho_m<1$. Empirical enumeration in App.~A.11 further confirms close agreement with the joint oracle. Together, the bound and oracle agreement establish marginal ranking as an inference-compatible relaxation of the joint objective.

\paragraph{A cheap closed form for the saliency.} \label{sec:hessian}
Computing $s_i$ from Eq.~\eqref{eq:saliency} still requires the full read-out $\mathbf{h}_i\mathbf{W}^{(i)}_{d}$. Writing the removal error as a quadratic form isolates the expensive part:
\begin{equation}
\begin{aligned}
s_i^2 &= g_i^2\,\big\|\mathbf{h}_i\,\mathbf{W}^{(i)}_{d}\big\|_2^2 = g_i^2\,\mathbf{h}_i\,\mathbf{H}_i\,\mathbf{h}_i^{\top}, \\
\mathbf{H}_i &= \mathbf{W}^{(i)}_{d}\big(\mathbf{W}^{(i)}_{d}\big)^{\!\top}\!\in\mathbb{R}^{d_f\times d_f}.
\end{aligned}
\label{eq:hessian}
\end{equation}
Because the read-out is linear, this equality is exact, and $\mathbf{H}_i$ provides a fixed output-sensitivity Gram matrix. The full quadratic form costs $O(d_f^2)$ per expert, so we retain $\mathrm{diag}(\mathbf{H}_i)=\mathrm{diag}(r_{i,1}^2,\dots,r_{i,d_f}^2)$, where $r_{i,j}=\|\mathbf{W}^{(i)}_{d}[j,:]\|_2$ is precomputed. App.~A.9 bounds the resulting score error by the off-diagonal residual and shows that Top-$K'$ is preserved when total error is below the exact keep--skip margin. The empirical matrix structure and selection fidelity are evaluated in Apps.~A.10 and~A.11. The diagonal approximation yields
\begin{equation}
s_i\ \approx\ g_i\,\big\|\,\mathbf{h}_i(\mathbf{x})\odot \mathbf{r}_i\,\big\|_2 \;=\; g_i\Big(\textstyle\sum_{j} h_{i,j}^2\,r_{i,j}^2\Big)^{1/2}, \label{eq:closed}
\end{equation}
whose per-neuron weights $\mathbf{r}_i$ depend only on frozen parameters and are \textbf{precomputed offline}. Unlike score-based selection, which uses $g_i$ alone, Eq.~\eqref{eq:closed} also accounts for the activation magnitude $|\mathbf{h}_i|$ and output sensitivity $\mathbf{r}_i$. This decomposition separates model-level output sensitivity, which is precomputed, from token-specific activation evidence evaluated online.

\subsection{Outlier-Driven GLU Activation Estimation} \label{sec:outlier} 
Eq.~\eqref{eq:closed} still requires $\mathbf{h}_i=\sigma(\mathbf{x}\mathbf{W}^{(i)}_g)\odot(\mathbf{x}\mathbf{W}^{(i)}_u)$, i.e., both projections of every routed expert, which would already consume most of the expert FLOPs. We avoid this by exploiting a well-documented property of LLM hidden states: their energy concentrates in a small set of \emph{outlier} channels of disproportionately large magnitude~\citep{dettmers2022llmint8,sun2024massive}, and the forward pass is dominated by this sparse, input-dependent support~\citep{lee2024cats,federici2025efficient}. Let $\Omega=\mathrm{Top}\text{-}\tau\big(|\mathbf{x}|\big)$ be the $\tau\!\ll\!d$ dominant coordinates of the current token, computed \emph{once} and shared across the layer's experts. Since both projections are linear in $\mathbf{x}$, the pre-activations are well approximated by the sparse product restricted to $\Omega$: 
\begin{equation} 
\hat{\mathbf{h}}_i \;=\; \sigma\!\big(\mathbf{x}_{\Omega}\,\mathbf{W}^{(i)}_{g}[\Omega,:]\big)\odot\big(\mathbf{x}_{\Omega}\,\mathbf{W}^{(i)}_{u}[\Omega,:]\big). \label{eq:outlier_approx} 
\end{equation} 
This costs $O(\tau d_f)$ rather than $O(d\,d_f)$ per expert. App.~A.9 bounds the omitted contribution by the omitted-channel energy and weight-operator norm, propagates it to saliency error, and states when Top-$K'$ is preserved. Substitution into Eq.~\eqref{eq:closed} gives $\hat{s}_i=g_i\|\hat{\mathbf{h}}_i\odot\mathbf{r}_i\|_2$. The set $\Omega$ is recomputed for each token. 

\subsection{Overall Procedure and Complexity} \label{sec:algo} 
For each token and MoE layer, the router selects $\mathcal{S}$ and constructs $\Omega$. Equations~\eqref{eq:outlier_approx} and~\eqref{eq:closed} score the routed experts, and only the top-$K'$ are evaluated exactly with their original gates. Counting gate, up, and down projections, Full-$K$ and CASE cost approximately $3Kdd_f$ and $3K'dd_f+2K\tau d_f$ FLOPs, respectively, giving a dense expert-projection ratio of $K'/K+2\tau/(3d)$. With $K'=K/2$ and $\tau/d=64/2048$, CASE skips $50\%$ of exact expert evaluations, while the estimator adds about $2\%$ of Full-$K$ expert-projection FLOPs. The end-to-end throughput evaluation includes routing, sorting, kernel-launch, and memory overheads. CASE is training-free and adds no parameters.

\begin{algorithm}[t] 
\caption{CASE Inference} \label{alg:case}
\begin{algorithmic}[1] 
\REQUIRE Hidden state $\mathbf{x}$, routed expert--gate pairs $\{(i,g_i):i\in\mathcal{S}\}$, target $K'$, outlier count $\tau$, precomputed row norms $\{\mathbf{r}_i\}$ 
\ENSURE Activated subset $\mathcal{S}'$, output $\mathbf{y}'$ 
\STATE Identify top-$\tau$ outlier channels $\Omega \leftarrow \text{Top-}\tau(|\mathbf{x}|)$ 
\FOR{each expert $i \in \mathcal{S}$} 
\STATE Compute approximate GLU activation $\hat{\mathbf{h}}_i$ on $\Omega$ (Eq.~\ref{eq:outlier_approx}) 
\STATE Estimate saliency: $\hat{s}_i \leftarrow g_i \|\hat{\mathbf{h}}_i \odot \mathbf{r}_i\|_2$ 
\ENDFOR 
\STATE Sort $\mathcal{S}$ by estimated saliency $\hat{s}_i$ in descending order 
\STATE $\mathcal{S}' \leftarrow$ top-$K'$ experts in sorted $\mathcal{S}$, retaining their original gates
\STATE Compute exact output: $\mathbf{y}' \leftarrow \sum_{i \in \mathcal{S}'} g_i E_i(\mathbf{x})$ 
\RETURN $\mathbf{y}'$ 
\end{algorithmic} 
\end{algorithm}

% END sec_methodology.tex

% BEGIN sec_experiments.tex
\section{Experiments}
\label{sec:experiments}

We evaluate CASE against existing training-free expert-skipping methods across five MoE models and ten benchmarks. We analyze the source of its gains, its behavior under varying sparsity, its effect on load balance, and its extension to multimodal tasks. Additional fidelity, adaptive-budget, and efficiency analyses are reported in Suppl.~B.

\subsection{Experimental Setup}
\label{sec:exp_setup}

\paragraph{Models and baselines.} We evaluate on five open-source MoE models spanning 7B--35B total parameters, 1B--3B active parameters, 64--256 experts, and Top-6/Top-8 routing: OLMoE-1B-7B-0125, DeepSeek-MoE-16B-base, Ling-mini-2.0, Qwen3-30B-A3B, and Qwen3.5-35B-A3B. We compare CASE against four training-free skipping methods that require neither weight modification nor extra parameters: Top-$K$ Reduction, NAEE~\citep{naee}, MC-MoE~\citep{mcmoe}, and MoDes~\citep{modes}. All methods target an average of $K/2$ exact expert evaluations, providing a matched expert-computation budget for the accuracy comparison. CASE evaluates exactly $K/2$ experts per token, while the adaptive baselines average 4.07--4.12 experts under the nominal Top-4 budget (Table~A.2). 

\paragraph{Benchmarks.} We use 10 benchmarks in two categories: General Knowledge \& Reasoning (MMLU~\citep{mmlu}, CMMLU~\citep{cmmlu}, ARC-Challenge~\citep{arc}, Winogrande~\citep{winogrande}, PIQA~\citep{piqa}) and Code \& Math (HumanEval(+)~\citep{humaneval}, MBPP(+)~\citep{mbpp}, GSM8K~\citep{gsm8k}). Calibration-based baselines follow the NAEE protocol. Model, baseline, benchmark, and testing-environment specifications are in Apps.~A.1--A.3.

\subsection{Main Results}
\label{sec:main_results}

\begin{figure}[!t]
	\centering
	\includegraphics[width=\linewidth]{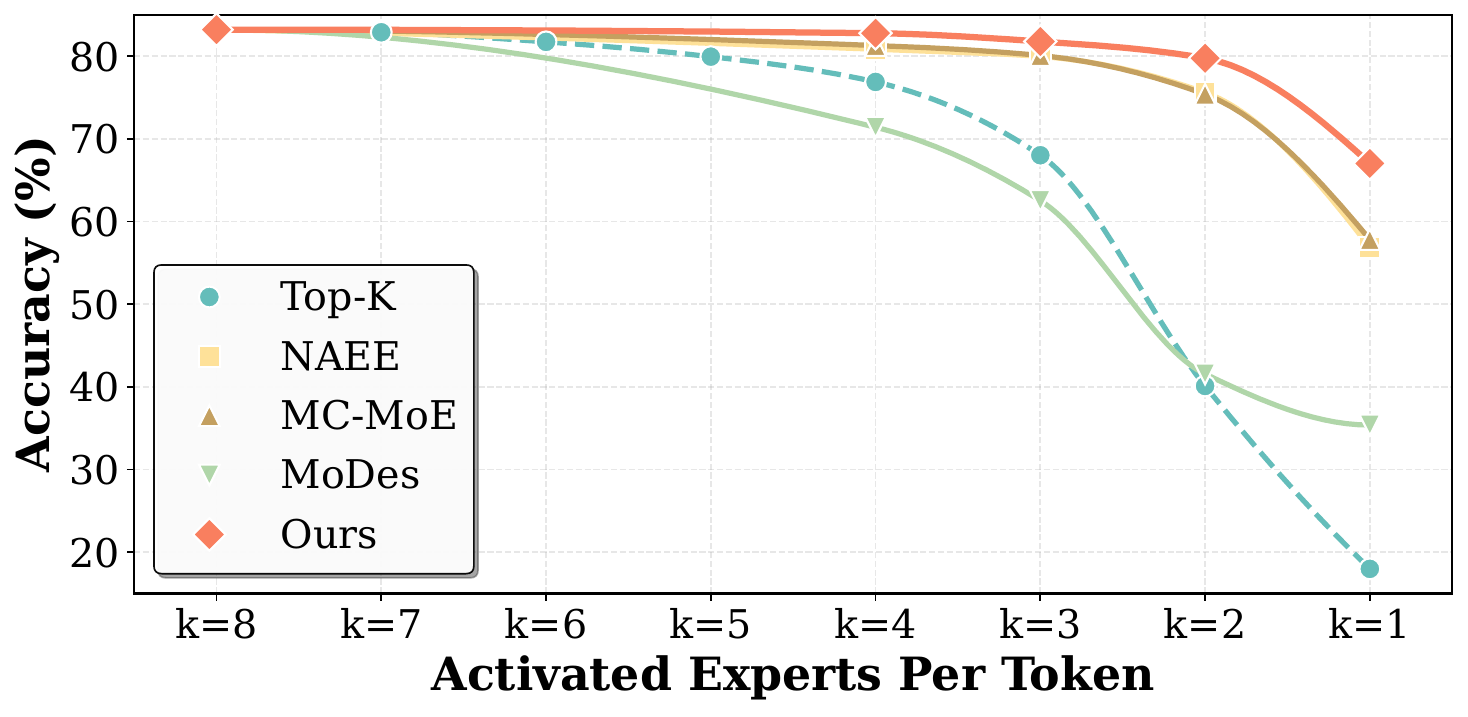}
	\caption{Top-$k$ ablation on Qwen3.5-35B-A3B: average accuracy across ten benchmarks. CASE (red) decays gradually and monotonically as the number of activated experts decreases from $k{=}8$ to $k{=}1$, while the naive Top-$k$ baseline (blue) drops sharply below $k{=}4$.}
	\label{fig:topk_ablation}
\end{figure}

Table~\ref{tab:all_results} reports per-benchmark accuracy and category averages across five models at the same exact-expert budget, $K\rightarrow K/2$ (50\% skipping). Figure~\ref{fig:topk_ablation} complements this fixed-budget comparison by tracing accuracy across sparsity levels.

\begin{table*}[tbp]
    \centering
    \small
    \setlength{\tabcolsep}{2.8pt}
    \begin{tabular}{l|ccccc|c|ccccc|c}
    \toprule
    \textbf{Method} & \textbf{MMLU} & \textbf{CMMLU} & \textbf{ARC} & \textbf{WG} & \textbf{PIQA} & \textbf{Know. \& Reas.} & \textbf{HE} & \textbf{HE+} & \textbf{MP} & \textbf{MP+} & \textbf{GSM} & \textbf{Code \& Math} \\
    \midrule
    \multicolumn{13}{c}{\textbf{OLMoE-1B-7B-0125 (Top-8 $\rightarrow$ 4)}} \\
    \midrule
    Top-8 \texttt{\footnotesize{(Full K)}} & 55.09 & 34.86 & 55.89 & 72.06 & 78.73 & 59.33 \texttt{\footnotesize{(100\%)}} & 12.20 & 10.98 & 31.48 & 24.34 & 43.29 & 24.46 \texttt{\footnotesize{(100\%)}} \\
    \midrule
    Top-4 \texttt{\footnotesize{(K/2)}} & 50.34 & 31.77 & 49.32 & 65.75 & 76.66 & 54.77 \texttt{\footnotesize{(92.3\%)}} & \underline{10.97} & \underline{7.94} & \underline{24.34} & \underline{19.58} & \underline{30.48} & \underline{18.66 \texttt{\footnotesize{(76.3\%)}}} \\
    NAEE\texttt{\footnotesize{(ACL24)}} & 50.33 & 31.61 & 48.81 & 65.35 & 76.99 & 54.62 \texttt{\footnotesize{(92.1\%)}} & 9.76 & 7.93 & 21.69 & 16.14 & 25.85 & 16.27 \texttt{\footnotesize{(66.5\%)}} \\
    MC-MoE\texttt{\footnotesize{(ICLR25)}} & \underline{52.54} & \underline{32.39} & \textbf{54.61} & \underline{67.09} & \underline{77.20} & \underline{56.77 \texttt{\footnotesize{(95.7\%)}}} & 9.76 & 7.93 & 22.83 & 18.51 & 27.12 & 17.23 \texttt{\footnotesize{(70.4\%)}} \\
    MoDes\texttt{\footnotesize{(CVPR26)}} & 50.58 & \textbf{32.74} & 44.14 & 60.14 & 70.55 & 51.63 \texttt{\footnotesize{(87.0\%)}} & 7.82 & 5.70 & 18.64 & 12.21 & 20.11 & 12.90 \texttt{\footnotesize{(52.7\%)}} \\
    \textbf{CASE} & \textbf{53.32} & 31.99 & \underline{53.67} & \textbf{68.67} & \textbf{78.45} & \textbf{57.22 \texttt{\footnotesize{(96.4\%)}}} & \textbf{11.98} & \textbf{10.15} & \textbf{30.95} & \textbf{23.78} & \textbf{37.00} & \textbf{22.77 \texttt{\footnotesize{(93.1\%)}}} \\
    \midrule
    \multicolumn{13}{c}{\textbf{DeepSeek-MoE-16B-base (Top-6 $\rightarrow$ 3)}} \\
    \midrule
    Top-6\texttt{\footnotesize{(Full K)}} & 43.82 & 41.96 & 48.55 & 74.19 & 78.56 & 57.42 \texttt{\footnotesize{(100\%)}} & 26.22 & 20.73 & 52.91 & 41.80 & 15.01 & 31.33 \texttt{\footnotesize{(100\%)}} \\
    \midrule
    Top-3\texttt{\footnotesize{(K/2)}} & 39.74 & 38.33 & 46.50 & 72.69 & \underline{78.78} & 55.21 \texttt{\footnotesize{(96.2\%)}} & 23.17 & \underline{18.90} & 48.68 & \underline{39.42} & 11.53 & 28.34 \texttt{\footnotesize{(90.5\%)}} \\
    NAEE\texttt{\footnotesize{(ACL24)}} & \underline{40.15} & \underline{39.40} & 46.70 & 72.53 & 78.67 & 55.49 \texttt{\footnotesize{(96.6\%)}} & 23.78 & 18.29 & 48.83 & 37.77 & 11.98 & 28.13 \texttt{\footnotesize{(89.8\%)}} \\
    MC-MoE\texttt{\footnotesize{(ICLR25)}} & 40.04 & 39.26 & \underline{46.93} & \underline{73.48} & 78.67 & \underline{55.68 \texttt{\footnotesize{(97.0\%)}}} & \underline{24.39} & 18.29 & \underline{48.94} & 38.89 & \underline{12.05} & \underline{28.51 \texttt{\footnotesize{(91.0\%)}}} \\
    MoDes\texttt{\footnotesize{(CVPR26)}} & 37.98 & 37.19 & 44.71 & 72.53 & 78.67 & 54.22 \texttt{\footnotesize{(94.4\%)}} & 22.56 & 18.29 & 45.50 & 36.24 & 11.14 & 26.75 \texttt{\footnotesize{(85.4\%)}} \\
    \textbf{CASE} & \textbf{42.54} & \textbf{40.17} & \textbf{48.72} & \textbf{73.72} & \textbf{78.78} & \textbf{56.79 \texttt{\footnotesize{(98.9\%)}}} & \textbf{26.02} & \textbf{20.51} & \textbf{52.35} & \textbf{41.27} & \textbf{15.31} & \textbf{31.09 \texttt{\footnotesize{(99.2\%)}}} \\
    \midrule
    \multicolumn{13}{c}{\textbf{Ling-mini-2.0 (Top-8 $\rightarrow$ 4)}} \\
    \midrule
    Top-8 \texttt{\footnotesize{(Full K)}} & 69.58 & 79.22 & 59.73 & 63.77 & 78.07 & 70.07 \texttt{\footnotesize{(100\%)}} & 88.42 & 83.54 & 76.46 & 64.00 & 88.02 & 80.09 \texttt{\footnotesize{(100\%)}} \\
    \midrule
    Top-4 \texttt{\footnotesize{(K/2)}} & 62.88 & 74.46 & 55.80 & 57.77 & 74.97 & 65.18 \texttt{\footnotesize{(93.0\%)}} & 81.71 & 76.22 & 69.84 & 61.38 & 75.06 & 72.84 \texttt{\footnotesize{(90.9\%)}} \\
    NAEE\texttt{\footnotesize{(ACL24)}} & 67.54 & 77.47 & 58.36 & 62.27 & \underline{77.26} & 68.58 \texttt{\footnotesize{(97.9\%)}} & \underline{86.59} & \textbf{82.31} & 75.66 & 63.49 & 85.82 & 78.77 \texttt{\footnotesize{(98.4\%)}} \\
    MC-MoE\texttt{\footnotesize{(ICLR25)}} & \underline{67.82} & \underline{78.10} & \textbf{59.90} & 62.66 & 76.50 & \underline{69.00 \texttt{\footnotesize{(98.5\%)}}} & 85.37 & \underline{81.10} & \underline{76.46} & \underline{64.55} & \underline{87.49} & \underline{78.99 \texttt{\footnotesize{(98.6\%)}}} \\
    MoDes\texttt{\footnotesize{(CVPR26)}} & 63.73 & 74.68 & 56.83 & \underline{63.46} & 77.09 & 67.16 \texttt{\footnotesize{(95.8\%)}} & 85.54 & 78.66 & 73.55 & 62.70 & 81.88 & 76.47 \texttt{\footnotesize{(95.5\%)}} \\
    \textbf{CASE} & \textbf{67.95} & \textbf{78.18} & \underline{59.81} & \textbf{64.72} & \textbf{77.48} & \textbf{69.63 \texttt{\footnotesize{(99.4\%)}}} & \textbf{86.60} & \textbf{82.31} & \textbf{76.74} & \textbf{65.37} & \textbf{87.72} & \textbf{79.75 \texttt{\footnotesize{(99.6\%)}}} \\
    \midrule
    \multicolumn{13}{c}{\textbf{Qwen3-30B-A3B (Top-8 $\rightarrow$ 4)}} \\
    \midrule
    Top-8\texttt{\footnotesize{(Full K)}} & 79.68 & 83.90 & 67.15 & 69.93 & 79.43 & 76.02 \texttt{\footnotesize{(100\%)}} & 92.68 & 87.80 & 86.24 & 73.28 & 91.96 & 86.39 \texttt{\footnotesize{(100\%)}} \\
    \midrule
    Top-4\texttt{\footnotesize{(K/2)}} & 74.65 & 78.33 & 59.73 & 65.11 & 76.82 & 70.93 \texttt{\footnotesize{(93.3\%)}} & 82.93 & 77.44 & 74.07 & 62.43 & 80.36 & 75.45 \texttt{\footnotesize{(87.3\%)}} \\
    NAEE\texttt{\footnotesize{(ACL24)}} & 77.61 & 81.51 & 64.42 & \textbf{69.14} & \underline{78.07} & 74.15 \texttt{\footnotesize{(97.5\%)}} & \underline{84.76} & 79.26 & 81.48 & 69.84 & 90.67 & 81.20 \texttt{\footnotesize{(94.0\%)}} \\
    MC-MoE\texttt{\footnotesize{(ICLR25)}} & 77.71 & \underline{81.79} & \underline{66.38} & 68.90 & 77.69 & \underline{74.49 \texttt{\footnotesize{(98.0\%)}}} & 84.75 & \underline{79.88} & 83.33 & \underline{73.01} & \underline{90.82} & \underline{82.36 \texttt{\footnotesize{(95.3\%)}}} \\
    MoDes\texttt{\footnotesize{(CVPR26)}} & \underline{77.73} & 81.73 & 63.40 & 68.67 & 76.55 & 73.62 \texttt{\footnotesize{(96.8\%)}} & 84.15 & 78.05 & \underline{83.60} & 70.37 & 90.00 & 81.23 \texttt{\footnotesize{(94.0\%)}} \\
    \textbf{CASE} & \textbf{78.58} & \textbf{82.84} & \textbf{66.44} & \underline{69.07} & \textbf{78.56} & \textbf{75.10 \texttt{\footnotesize{(98.8\%)}}} & \textbf{92.27} & \textbf{87.40} & \textbf{86.24} & \textbf{73.34} & \textbf{91.51} & \textbf{86.15 \texttt{\footnotesize{(99.7\%)}}} \\
    \midrule
    \multicolumn{13}{c}{\textbf{Qwen3.5-35B-A3B (Top-8 $\rightarrow$ 4)}} \\
    \midrule
    Top-8\texttt{\footnotesize{(Full K)}} & 84.62 & 85.32 & 69.37 & 76.40 & 82.70 & 79.68 \texttt{\footnotesize{(100\%)}} & 94.51 & 89.02 & 87.04 & 71.97 & 91.36 & 86.78 \texttt{\footnotesize{(100\%)}} \\
    \midrule
    Top-4\texttt{\footnotesize{(K/2)}} & 74.68 & 83.17 & 63.31 & 70.88 & 80.25 & 74.46 \texttt{\footnotesize{(93.4\%)}} & 90.24 & 82.93 & 83.07 & 68.52 & 71.95 & 79.34 \texttt{\footnotesize{(91.4\%)}} \\
    NAEE\texttt{\footnotesize{(ACL24)}} & 83.74 & \underline{84.50} & 68.60 & \underline{74.19} & \underline{81.94} & \underline{78.59 \texttt{\footnotesize{(98.6\%)}}} & 90.85 & 85.37 & 85.71 & \underline{70.63} & 83.09 & 83.13 \texttt{\footnotesize{(95.8\%)}} \\
    MC-MoE\texttt{\footnotesize{(ICLR25)}} & 83.88 & 84.42 & \underline{69.03} & 73.09 & \textbf{82.21} & 78.53 \texttt{\footnotesize{(98.6\%)}} & \underline{93.21} & \underline{86.47} & \textbf{86.14} & \textbf{71.21} & 84.46 & \underline{84.30 \texttt{\footnotesize{(97.1\%)}}} \\
    MoDes\texttt{\footnotesize{(CVPR26)}} & \underline{84.29} & 84.36 & 66.72 & 72.45 & 80.20 & 77.60 \texttt{\footnotesize{(97.4\%)}} & 70.12 & 64.02 & 58.47 & 48.68 & \underline{84.91} & 65.24 \texttt{\footnotesize{(75.2\%)}} \\
    \textbf{CASE} & \textbf{84.42} & \textbf{84.93} & \textbf{69.27} & \textbf{75.93} & 81.77 & \textbf{79.26 \texttt{\footnotesize{(99.5\%)}}} & \textbf{95.73} & \textbf{89.02} & \underline{85.98} & 70.30 & \textbf{90.67} & \textbf{86.34 \texttt{\footnotesize{(99.5\%)}}} \\
    \bottomrule
    \end{tabular}
    \caption{\textbf{Main results across five MoE models and ten benchmarks}, reported as accuracy (\%). \textbf{``Know. \& Reas.''} is the average accuracy over the five knowledge-and-reasoning benchmarks (MMLU, CMMLU, ARC, WG, PIQA); \textbf{``Code \& Math''} is the average over the five code-and-math benchmarks (HE, HE+, MP, MP+, GSM). The percentage in parentheses is the accuracy retained relative to the Full-$K$ model. Among the skipping methods, the best result per column is \textbf{bolded} and the second best is \underline{underlined}.}
    \label{tab:all_results}
\end{table*}

\paragraph{CASE ranks first on all 10 model-category pairs.} It leads on every model and both task categories, while the strongest gating-score baseline, MC-MoE, never surpasses it on a category average. This pattern is consistent with the mismatch examined in Figure~\ref{fig:loss_share_heatmap}: gating scores encode the router's preference but not an expert's marginal effect on the output. A moderately ranked expert can emit a large-norm output, while a top-ranked one can emit a near-zero output. Compared with ranking by gating score, CASE reduces the Top-4 misselection rate, the fraction of retained experts outside the oracle set, by $40.7\%$ (App.~A.11).

\paragraph{The advantage is largest on Code \& Math.} CASE leads the strongest non-CASE method by 0.76--4.11 points on Code \& Math (e.g., $+4.11$ on OLMoE and $+3.79$ on Qwen3-30B-A3B), versus 0.45--1.11 points on Knowledge \& Reasoning. This pattern is consistent with multi-step generation being sensitive to omitting an expert with a large output contribution. Routing scores may not reliably identify them.

\paragraph{CASE retains most full-model accuracy at a 50\% budget.} On the four larger models it retains 98.8--99.7\% of the full-model category averages (DeepSeek-MoE-16B: 98.9\%/99.2\%; Ling-mini-2.0: 99.4\%/99.6\%; Qwen3-30B-A3B: 98.8\%/99.7\%; Qwen3.5-35B-A3B: 99.5\%/99.5\%), indicating substantial redundancy in fixed Top-$K$ routing. On the smallest model, OLMoE, retention is lower (96.4\%/93.1\%) but still highest among all methods. On two 100B+ MoE models, CASE retains 98.6--100.4\% of the full-model category averages, compared with 85.0--96.2\% for naive Top-$K/2$ reduction (App.~A.5). MoDes, designed for modality-aware vision-language routing, falls below naive Top-$K$ reduction on OLMoE and DeepSeek-MoE-16B in this language-only evaluation. Across five stochastic runs on two representative models, category-level standard deviations remain below $0.3$ points and CASE preserves its ranking over all baselines (App.~A.4).

\paragraph{Sparsity levels.} Figure~\ref{fig:topk_ablation} varies the number of activated experts on Qwen3.5-35B-A3B from $k{=}8$ to $k{=}1$. All methods behave similarly at mild compression ($k{=}6,7$), but the gap widens at $k{=}4$ and grows sharply below $k{=}3$: CASE decays gently and monotonically while naive Top-$k$ and MoDes drop steeply. At $k{=}2$, CASE skips 75\% of the exact expert evaluations and remains close to the full model; at $k{=}1$, it reaches about 67\% average accuracy, roughly 9 points above the strongest non-CASE baseline.

% END sec_experiments.tex

% BEGIN sec_discussion.tex

\subsection{Layer-wise Distortion Analysis}
\label{sec:layer_loss}

\begin{figure}[t]
    \centering
    \includegraphics[width=\linewidth]{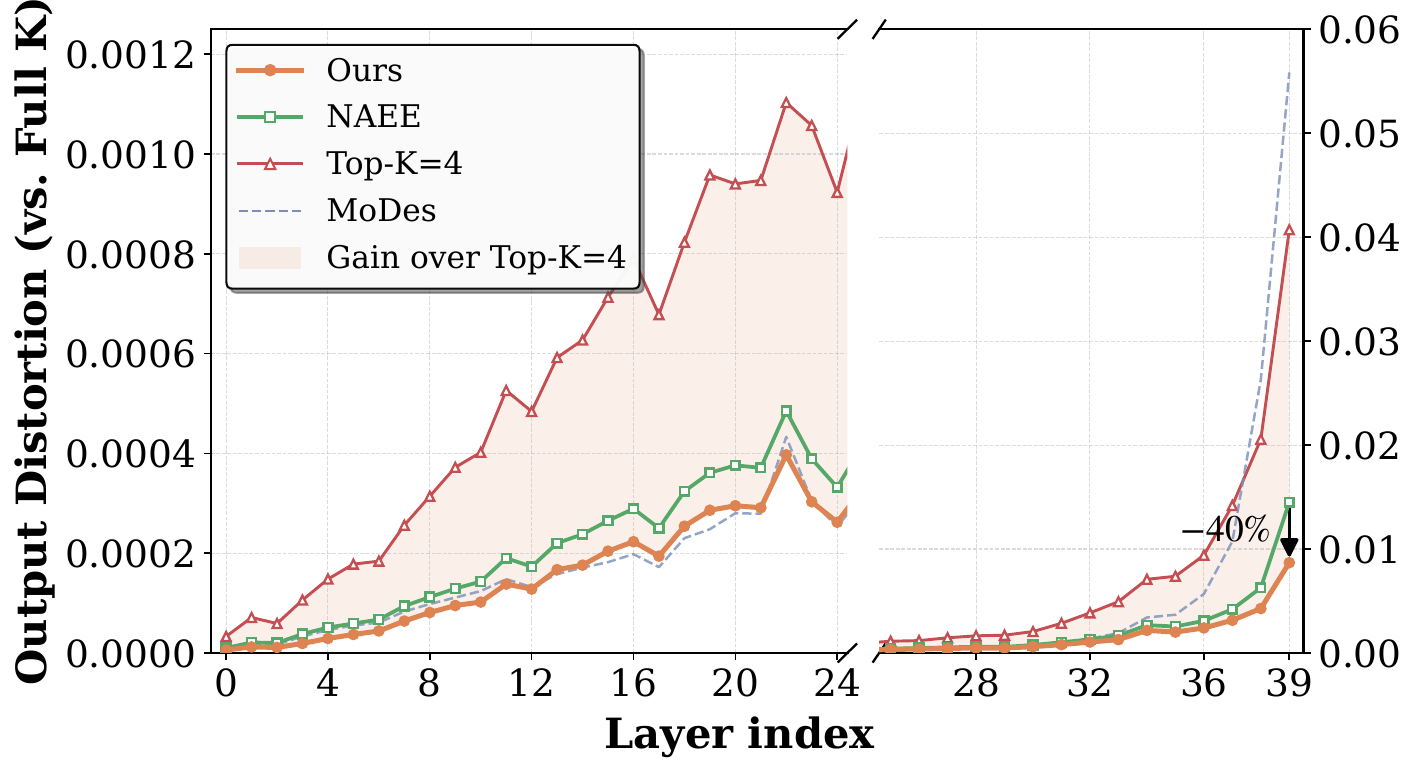}
    \caption{Qwen3.5-35B-A3B per-layer output distortion when skipping 50\% of experts (K=8 $\rightarrow$ K=4). \emph{Distortion} at a layer is the mean squared error between that layer's output under each skipping method and its full Top-$K$ output, averaged over tokens.}
    \label{fig:layer_loss}
\end{figure}

Figure~\ref{fig:layer_loss} shows the per-layer output distortion on Qwen3.5-35B-A3B when reducing from Top-8 to Top-4. CASE has the lowest perturbation at every depth and remains below naive Top-4 throughout the network. The gap over the baselines widens in later layers, reaching about a 40\% reduction relative to the best gating-score baseline at the final layer and showing that CASE preserves its layer-wise advantage throughout the network.

\subsection{Ablation Studies}
\label{sec:ablation}

\paragraph{Outlier channels.} More outlier channels improve accuracy, with diminishing returns beyond
$\boldsymbol{|\Omega|}=64$ (Table~\ref{tab:outlier_channels}). We therefore set $\boldsymbol{|\Omega|}=64$ as the
default. The importance estimate uses only these $\boldsymbol{|\Omega|}$ sparse
channels and precomputed output-sensitivity weights, so it introduces no
additional dense matrix multiplication. Relative to
the three dense projections of the SwiGLU FFN (gate, up, and down), the added
computation scales as
$\frac{2}{3}\cdot\frac{\tau}{d_{\text{model}}}
 = \frac{2}{3}\cdot\frac{64}{2048}\approx 2\%$.
Here $d_{\text{model}}=2048$ is the hidden size of all five models in the main
evaluation. For Qwen3.5-122B-A10B, whose hidden size
is $d_{\text{model}}=3072$, we scale the configuration proportionally from $64$
to $96$ so that the \emph{same ratio} is preserved.

\paragraph{Importance metric.} We compare three importance criteria: the gating score $g_i$, the approximate expert output $\|\hat{\mathbf{h}}_i\odot\mathbf{r}_i\|_2$, and their product $g_i \cdot \|\hat{\mathbf{h}}_i\odot\mathbf{r}_i\|_2$ (Table~\ref{tab:importance}). The gating score captures the router's preference but ignores how much an expert contributes, whereas $\|\hat{\mathbf{h}}_i\odot\mathbf{r}_i\|_2$ roughly measures output scale but ignores router confidence. Their product combines both signals, favoring experts that are strongly gated and have large estimated outputs. Each term alone is an imperfect indicator, and their combination achieves the best performance across all three models.

\subsection{Multimodal Extension}
\begin{figure}[!ht]
    \centering
    \includegraphics[width=\linewidth,
  height=0.21\textheight]{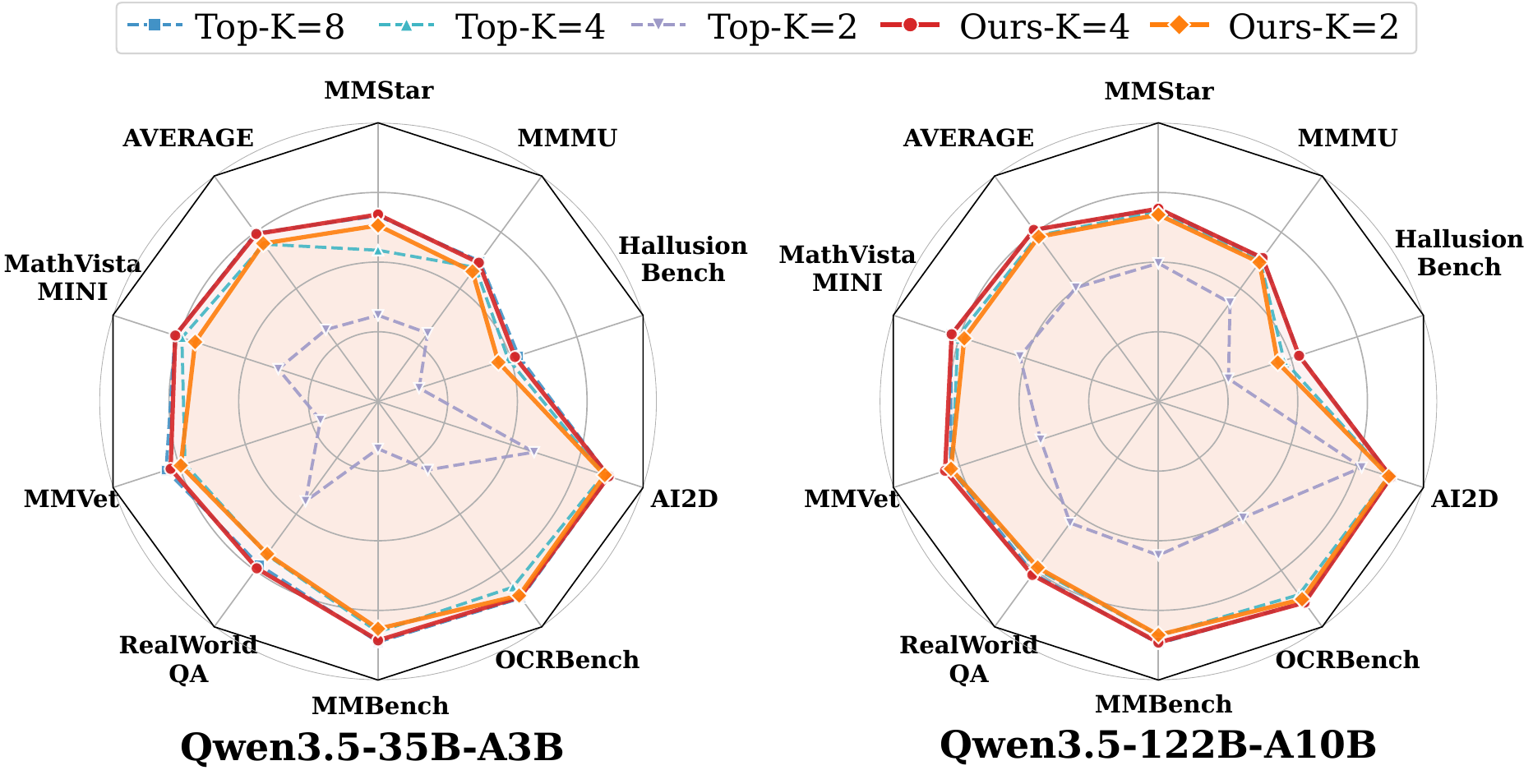}
    \caption{Multimodal evaluation on Qwen3.5-35B-A3B (left) and Qwen3.5-122B-A10B (right). CASE remains accurate across nine benchmarks at 25--50\% expert activation, whereas naive Top-2 degrades sharply.}
    \label{fig:multimodal_radar}
\end{figure}

To test the criterion beyond text, we apply CASE to two Qwen3.5 models across nine vision-language benchmarks (Figure~\ref{fig:multimodal_radar}). Benchmark details appear in App.~A.7, with detailed results for each dataset reported in Table~A.6. At 50\% activation (Top-8 $\rightarrow$ Top-4), the average score is within $0.4$ points of the full model at both scales. At 25\% activation (Top-8 $\rightarrow$ Top-2), CASE retains 95.4\% and 97.2\% of the full-model averages, compared with 57.0\% and 74.8\% for naive Top-2 reduction. These results support the applicability of contribution-aware selection to multimodal inference.

\begin{table}[ht]
	\centering
	\small
	\begin{tabular}{c|ccccc}
		\toprule
		$\boldsymbol{|\Omega|}$ & 16 & 32 & 64 & 128 & 256 \\
		\midrule
		\textbf{Know. \& Reas.} & 78.83 & 79.01 & 79.26 & 79.32 & 79.36 \\
		\textbf{Code \& Math} & 85.55 & 86.04 & 86.34 & 86.68 & 86.49 \\
		\bottomrule
	\end{tabular}
	\caption{Performance of Qwen3.5-35B-A3B under varying numbers of outlier channels. $|\Omega|$ denotes the number of outlier channels. }
	\label{tab:outlier_channels}
\end{table}

\begin{table}[t]
	\centering
	\small
	\begin{tabular}{c@{\hspace{0.30cm}}|@{\hspace{0.30cm}}c@{\hspace{0.40cm}}c@{\hspace{0.40cm}}c@{\hspace{0.20cm}}}
		\toprule
		Model \textbackslash Metric & $g_i$ & $\,\|\hat{\mathbf{h}}_i\odot\mathbf{r}_i\|_2$ & $g_i\,\|\hat{\mathbf{h}}_i\odot\mathbf{r}_i\|_2$ \\
		\midrule
		OLMoE-1B-7B & 36.71 & 27.96 & 40.00 \\
		Qwen3-30B-A3B & 73.19 & 64.85 & 80.63 \\
		Qwen3.5-35B-A3B & 76.90 & 71.14 & 82.80 \\
		\bottomrule
	\end{tabular}
	\caption{Metric comparison across different MoE models. Results are the
		average accuracy (\%) over ten benchmarks with $K=4$ activated experts.}
	\label{tab:importance}
\end{table}

\subsection{Load Balancing}
\label{sec:load_balance}

\begin{figure}[t]
    \centering
    \includegraphics[width=\linewidth]{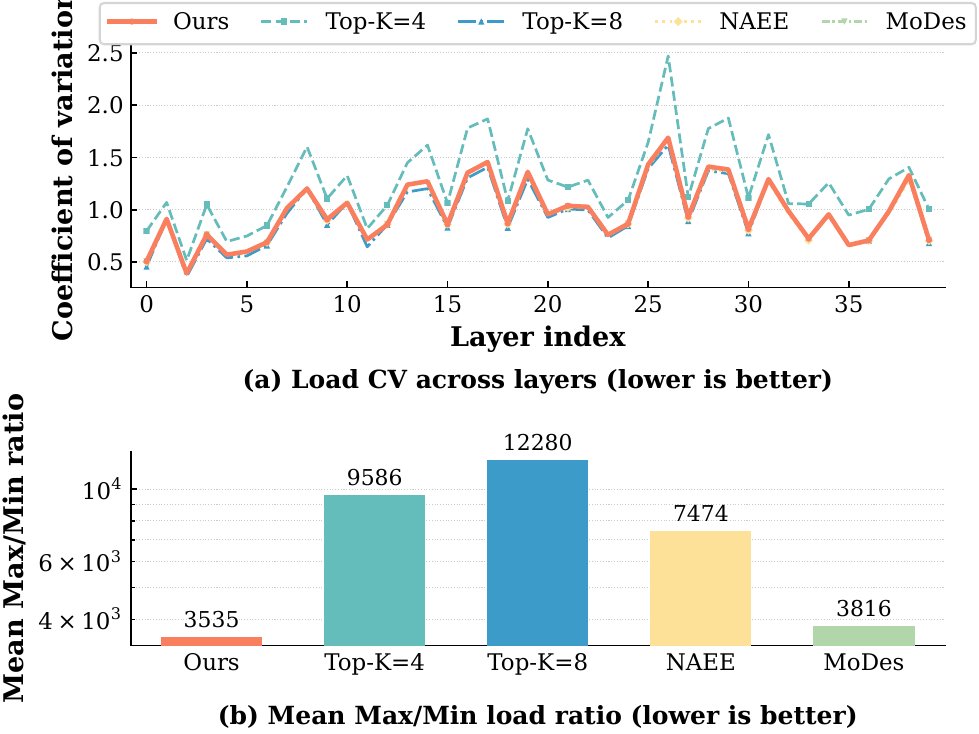}
    \caption{Expert traffic on Qwen3.5-35B-A3B. (a)~Per-layer CV, the primary measure: CASE follows full Top-8 and remains below naive Top-4. (b)~Mean max-to-min ratio, a secondary diagnostic sensitive to nearly unused experts.}
    \label{fig:load_balance}
\end{figure}

We assess expert traffic on Qwen3.5-35B-A3B using per-layer load CV as the primary measure and mean max-to-min ratio as a secondary diagnostic (Figure~\ref{fig:load_balance}); lower is more uniform. CASE closely follows full Top-8 and remains below naive Top-4 in CV. The max-to-min ratio is sensitive to nearly unused experts and is therefore interpreted only as a secondary diagnostic. Under this metric, CASE is also below the other evaluated methods. Overall, CASE preserves relatively more uniform expert traffic than naive Top-4 under the 50\% skipping budget.

\begin{figure}[!ht]
    \centering
    \includegraphics[width=\linewidth]{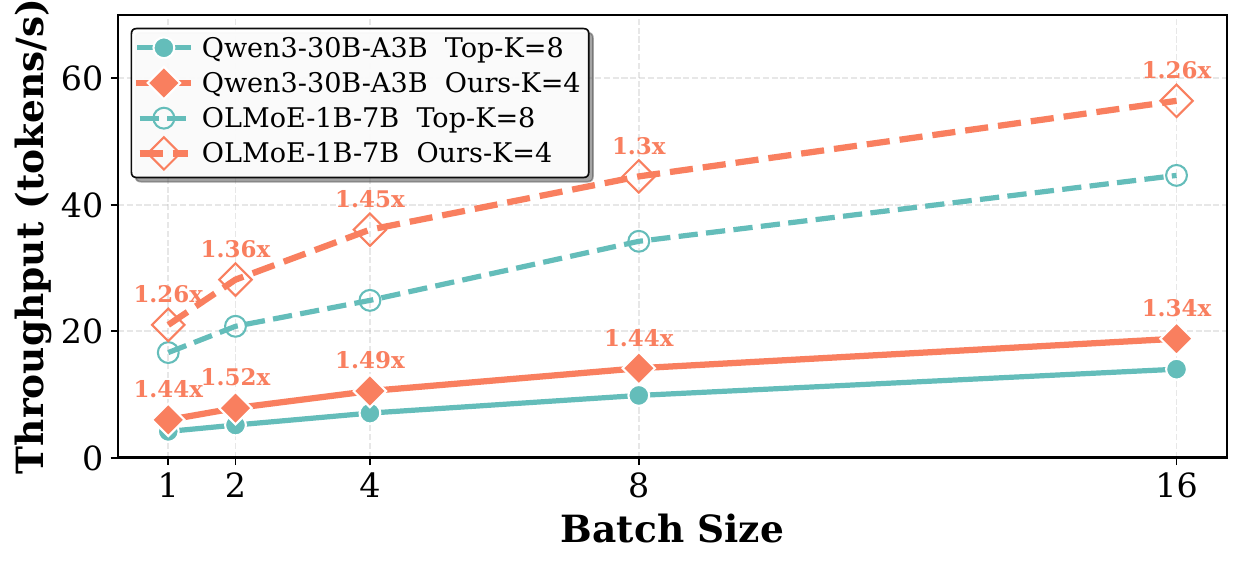}
    \caption{End-to-end inference throughput comparison between CASE (Ours-K=4) and the Top-8 baseline on Qwen3-30B-A3B and OLMoE-1B-7B, evaluated with an input sequence length of 4,096 tokens and an output length of 256 tokens. Labels show speedup over Top-8.}
    \label{fig:performance}
\end{figure} 

\subsection{End-to-end Throughput Acceleration}
\label{sec:acceleration_throughput}

With a custom fused Triton kernel that evaluates the saliency estimator on only the shared outlier channels (App.~A.12), CASE improves end-to-end throughput over Full Top-8 across all measured batch sizes on Qwen3-30B-A3B and OLMoE-1B-7B (Figure~\ref{fig:performance}). At the fixed sequence lengths in the caption, speedups range from 1.26$\times$ to 1.52$\times$ and include estimator, ranking, and kernel overheads.

% END sec_discussion.tex

% BEGIN sec_conclusion.tex
\section{Conclusion}
\label{sec:conclusion}

We presented CASE, a training-free method that estimates the contribution of routed experts and skips those with limited impact. Across five MoE models ranging from 7B to 35B, it consistently outperforms existing methods while preserving over $99\%$ of full-model accuracy on most models with only half of the experts activated, achieving particularly strong gains on code and math tasks. The method further generalizes to vision-language models and delivers up to $1.5\times$ end-to-end speedup, establishing CASE as an effective and practical solution for efficient MoE inference.
% END sec_conclusion.tex

\clearpage
\nocite{mmstar,hallusionbench,ai2d,mmbench,ocrbench,mathvista,raffel2023,realworldqa,mmvet,mmmu}
\begingroup
\small
\bibliography{aaai2027}
\endgroup

\clearpage
\onecolumn
\appendix
\setcounter{secnumdepth}{2}
\setcounter{table}{0}
\renewcommand{\thetable}{A.\arabic{table}}
\setcounter{figure}{0}
\renewcommand{\thefigure}{A.\arabic{figure}}
\setcounter{equation}{0}
\renewcommand{\theequation}{A.\arabic{equation}}
\section{Appendix}

\subsection{Model Details}
\label{sec:appendix_models}

Our main experiments use five open-source MoE models (Table~\ref{tab:model_details}, top), covering 7B--35B total parameters, 1B--3B active parameters, 64--256 experts, and Top-6/Top-8 routing. The multimodal study additionally uses two Qwen3.5 models (Table~\ref{tab:model_details}, bottom).

\begin{table}[htb]
    \centering
    \caption{Summary of evaluated MoE models.}
    \label{tab:model_details}
    \small
    \setlength{\tabcolsep}{3pt}
    \begin{tabular}{lccccc}
    \toprule
    \textbf{Model} & \textbf{Total Params} & \textbf{Active Params} & \textbf{Hidden Size} & \textbf{\#Experts} & \textbf{Top-$K$} \\
    \midrule
    \multicolumn{6}{l}{\emph{Main experiments}} \\
    OLMoE-1B-7B-0125       & 7B   & 1B   & 2048 & 64  & 8 \\
    DeepSeek-MoE-16B-base  & 16B  & 2.8B & 2048 & 64  & 6 \\
    Ling-mini-2.0          & 16B  & 1.4B & 2048 & 256  & 8 \\
    Qwen3-30B-A3B          & 30B  & 3B   & 2048 & 128 & 8 \\
    Qwen3.5-35B-A3B        & 35B  & 3B   & 2048 & 256 & 8 \\
    \midrule
    \multicolumn{6}{l}{\emph{Multimodal study}} \\
    Qwen3.5-35B-A3B     & 35B  & 3B  & 2048 & 256 & 8 \\
    Qwen3.5-122B-A10B   & 122B & 10B & 3072 & 256 & 8 \\
    \bottomrule
    \end{tabular}
\end{table}

\subsection{Baseline Details}
\label{sec:appendix_baselines}

We compare CASE against four training-free expert skipping methods, all operating without weight modification.

\textbf{Top-K Reduction.} This baseline directly lowers the number of activated experts from $K$ to $K/2$ at inference time, without a second-stage selection criterion beyond the router's top-$K/2$ scores. It provides a reference for performance under reduced computation.

\textbf{NAEE}~\citep{naee}. NAEE is a gating-score-based dynamic skipping method. We adapt it to the general Top-$K$ scenario following the thresholding procedure described in its appendix: experts from top-$i$ to top-$K$ are skipped if $\sum_{u=i}^{K} \pi^{(l)}_{\text{top-}u} < \beta^{(l)} \cdot \sum_{v=1}^{K} \pi^{(l)}_{\text{top-}v}$, where $\pi^{(l)}$ denotes the gating scores at layer $l$ and $\beta^{(l)}$ is a layer-wise threshold calibrated on C4.

\textbf{MC-MoE}~\citep{mcmoe}. MC-MoE dynamically determines the number of activated experts per token using gating scores. We apply an analogous adaptation for the pure language setting, following the same calibration protocol as NAEE.

\textbf{MoDes}~\citep{modes}. MoDes was originally designed for vision-language MoE models with modality-aware routing. We adapt it to language-only tasks following the same calibration protocol.

All baselines are implemented from their publicly released code. For methods requiring calibration, we follow the NAEE protocol: calibration data is sampled from the C4~\citep{raffel2023} dataset, forming 128 sequences of 2048 tokens each. To ensure consistent computation during the decode stage, CASE activates a
fixed number of $k$ experts per token; during prefill, it follows the same
global sorting strategy as other methods, using $2\%$ outlier channels. 

Table~\ref{tab:activated_k} reports the average number of experts evaluated by
each method. CASE and naive Top-$K/2$ each evaluate $4.00$ experts per token,
while the adaptive baselines average $4.07$--$4.12$.

\begin{table}[t]
    \centering
    \small
    \begin{tabular}{l|c}
    \toprule
    \textbf{Method} & \textbf{Avg.\ Activated Experts} \\
    \midrule
    Top-K=8 \texttt{\footnotesize{(Full)}} & 8.00 \\
    \midrule
    Top-K=4 \texttt{\footnotesize{(K/2)}} & 4.00 \\
    NAEE\texttt{\footnotesize{(ACL24)}}      & 4.10 \\
    MC-MoE\texttt{\footnotesize{(ICLR25)}}   & 4.12 \\
    MoDes\texttt{\footnotesize{(CVPR26)}}    & 4.07 \\
    \textbf{CASE (Ours)}                     & \textbf{4.00} \\
    \bottomrule
    \end{tabular}
    \caption{Average number of activated experts per method over all ten
    benchmarks under the 50\% skipping budget ($K{=}8\rightarrow4$). CASE and
    naive Top-$K$ reduction evaluate 4.00 experts per token; the adaptive
    baselines average 4.07--4.12. Per-layer activation counts are shown in
    Figure~\ref{fig:avgk_curves}.}
    \label{tab:activated_k}
\end{table}

\begin{figure}[t]
    \centering
    \includegraphics[width=0.6\linewidth]{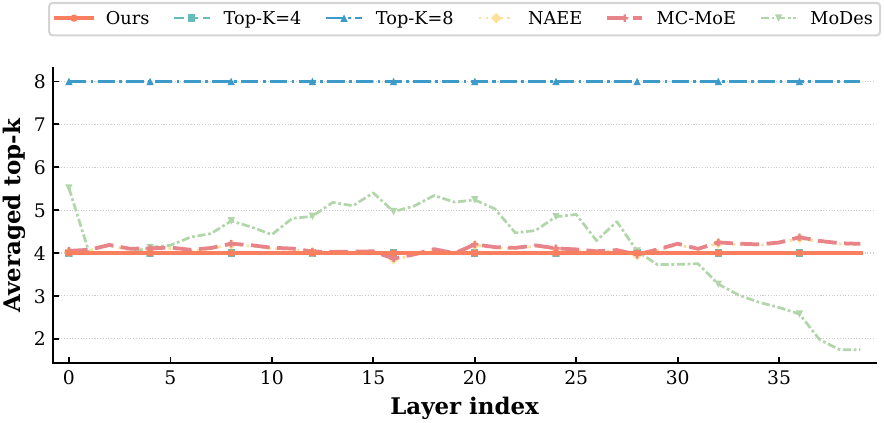}
    \caption{Per-layer average number of activated experts under the 50\%
    budget ($K{=}8\rightarrow4$). CASE and naive Top-$K$ reduction hold a
    constant 4 experts at every layer, whereas NAEE, MC-MoE, and MoDes
    allocate experts per layer and thus fluctuate around and above 4,
    yielding a higher average.}
    \label{fig:avgk_curves}
\end{figure}

\subsection{Language Benchmark Details}
\label{sec:appendix_benchmarks}

Our main experiments evaluate on 10 language benchmarks grouped into two categories based on the cognitive capabilities they assess.

\textbf{General Knowledge \& Reasoning.} Five benchmarks assessing broad factual knowledge, commonsense reasoning, and coreference resolution across English and Chinese:
\begin{itemize}[leftmargin=1.2em,itemsep=2pt,topsep=2pt]
    \item \textbf{MMLU}~\citep{mmlu} (5-shot): multiple-choice questions spanning 57 subjects across STEM, humanities, and social sciences, measuring broad factual and professional knowledge.
    \item \textbf{CMMLU}~\citep{cmmlu} (5-shot): a Chinese counterpart covering 67 topics, emphasizing China-specific knowledge and reasoning.
    \item \textbf{ARC-Challenge}~\citep{arc} (25-shot): the hard split of grade-school science questions, requiring reasoning beyond simple retrieval.
    \item \textbf{Winogrande}~\citep{winogrande} (5-shot): large-scale Winograd-schema problems probing commonsense coreference resolution.
    \item \textbf{PIQA}~\citep{piqa} (0-shot): physical commonsense reasoning about everyday situations.
\end{itemize}

\textbf{Code \& Math.} Five benchmarks requiring precise multi-step arithmetic reasoning, algorithmic problem-solving, and structured code generation:
\begin{itemize}[leftmargin=1.2em,itemsep=2pt,topsep=2pt]
    \item \textbf{HumanEval / HumanEval+}~\citep{humaneval} (0-shot): hand-written programming problems that synthesize a function from its docstring; the \texttt{+} variant adds test cases to reduce false positives.
    \item \textbf{MBPP / MBPP+}~\citep{mbpp} (0-shot): crowd-sourced entry-level Python programming problems; the \texttt{+} variant adds test cases to reduce false positives.
    \item \textbf{GSM8K}~\citep{gsm8k} (4-shot): grade-school math word problems requiring multi-step arithmetic reasoning.
\end{itemize}

HumanEval, HumanEval+, MBPP, and MBPP+ are evaluated using pass@1. General knowledge and reasoning tasks are evaluated using the \texttt{lm-evaluation-harness} framework; code and math tasks use \texttt{evalplus} for coding benchmarks and \texttt{lm-evaluation-harness} for GSM8K. All experiments are conducted on NVIDIA A100-80GB GPUs.

\subsection{Robustness to Random Seeds}
\label{sec:appendix_seeds}

The General Knowledge \& Reasoning benchmarks use log-likelihood argmax over candidate answers, making both their scoring and CASE's skipping deterministic functions of the hidden states. The Code \& Math benchmarks use sampled generation, so we repeat the full evaluation five times with different random seeds on two representative models, DeepSeek-MoE-16B-base and Qwen3-30B-A3B, under the same 50\% budget ($K\rightarrow K/2$). Table~\ref{tab:seed_results_cm} reports the mean $\pm$ standard deviation over the five runs. The standard deviations are typically below $0.3$ points on the category average, and the method ranking is stable across all five seeds. CASE's margin over the naive Top-$K/2$ reduction and the calibrated baselines remains larger than the observed run-to-run variation.

\begin{table*}[tbp]
    \centering
    \small
    \setlength{\tabcolsep}{5pt}
    \begin{tabular}{l|ccccc|c}
    \toprule
    \textbf{Method} & \textbf{HE} & \textbf{HE+} & \textbf{MP} & \textbf{MP+} & \textbf{GSM} & \textbf{Code \& Math} \\
    \midrule
    \multicolumn{7}{c}{\textbf{DeepSeek-MoE-16B-base (Top-6 $\rightarrow$ 3)}} \\
    \midrule
    Top-6 \texttt{\footnotesize{(Full K)}} & 26.10$\pm$0.17 & 20.85$\pm$0.29 & 52.78$\pm$0.61 & 41.66$\pm$0.46 & 15.08$\pm$0.26 & 31.29$\pm$0.28 \\
    \midrule
    Top-3 \texttt{\footnotesize{(K/2)}} & 23.29$\pm$0.35 & 18.78$\pm$0.31 & 48.55$\pm$0.58 & 39.55$\pm$0.53 & 11.61$\pm$0.24 & 28.36$\pm$0.36 \\
    NAEE\texttt{\footnotesize{(ACL24)}} & 23.66$\pm$0.28 & 18.41$\pm$0.25 & 48.71$\pm$0.60 & 37.89$\pm$0.55 & 12.06$\pm$0.18 & 28.15$\pm$0.31 \\
    MC-MoE\texttt{\footnotesize{(ICLR25)}} & 24.27$\pm$0.23 & 18.41$\pm$0.30 & 48.82$\pm$0.57 & 39.02$\pm$0.49 & 12.13$\pm$0.23 & 28.53$\pm$0.26 \\
    MoDes\texttt{\footnotesize{(CVPR26)}} & 22.44$\pm$0.20 & 18.41$\pm$0.28 & 45.38$\pm$0.63 & 36.37$\pm$0.52 & 11.22$\pm$0.19 & 26.76$\pm$0.29 \\
    CASE & 26.00$\pm$0.17 & 20.72$\pm$0.23 & 52.47$\pm$0.55 & 41.14$\pm$0.44 & 15.23$\pm$0.22 & 31.16$\pm$0.22 \\
    \midrule
    \multicolumn{7}{c}{\textbf{Qwen3-30B-A3B (Top-8 $\rightarrow$ 4)}} \\
    \midrule
    Top-8 \texttt{\footnotesize{(Full K)}} & 92.56$\pm$0.14 & 87.68$\pm$0.19 & 86.36$\pm$0.31 & 73.40$\pm$0.36 & 91.88$\pm$0.16 & 86.38$\pm$0.19 \\
    \midrule
    Top-4 \texttt{\footnotesize{(K/2)}} & 82.81$\pm$0.25 & 77.56$\pm$0.21 & 73.95$\pm$0.39 & 62.55$\pm$0.44 & 80.28$\pm$0.18 & 75.43$\pm$0.26 \\
    NAEE\texttt{\footnotesize{(ACL24)}} & 84.64$\pm$0.28 & 79.38$\pm$0.24 & 81.36$\pm$0.32 & 69.96$\pm$0.55 & 90.59$\pm$0.28 & 81.19$\pm$0.29 \\
    MC-MoE\texttt{\footnotesize{(ICLR25)}} & 84.63$\pm$0.26 & 80.00$\pm$0.30 & 83.21$\pm$0.57 & 73.13$\pm$0.38 & 90.74$\pm$0.23 & 82.34$\pm$0.26 \\
    MoDes\texttt{\footnotesize{(CVPR26)}} & 84.03$\pm$0.19 & 78.17$\pm$0.27 & 83.48$\pm$0.33 & 70.49$\pm$0.51 & 89.92$\pm$0.29 & 81.22$\pm$0.28 \\
    CASE & 92.15$\pm$0.27 & 87.52$\pm$0.29 & 86.12$\pm$0.30 & 73.46$\pm$0.23 & 91.43$\pm$0.25 & 86.14$\pm$0.22 \\
    \bottomrule
    \end{tabular}
    \caption{\textbf{Robustness to random seeds (Code \& Math).} Mean $\pm$ standard deviation over five runs with different random seeds, for two representative models under the same 50\% budget ($K\rightarrow K/2$) as the main-paper experiments. ``\texttt{\footnotesize{(Full K)}}'' denotes the original Top-$K$ model without skipping and ``\texttt{\footnotesize{(K/2)}}'' the naive Top-$K/2$ reduction baseline. The method ranking is unchanged across all seeds.}
    \label{tab:seed_results_cm}
\end{table*}

\subsection{Results on 100B+ MoE Models}
\label{sec:appendix_large}

To test whether the behavior reported in the main paper extends to larger models, we evaluate CASE on two 100B+ MoE models, Qwen3-235B-A22B and Qwen3.5-122B-A10B, under the same 50\% budget ($K\!=\!8\rightarrow4$) and ten benchmarks. Table~\ref{tab:large_results} reports per-benchmark accuracy and the two category averages. On both models CASE retains 98.8--100.4\% of the full-model category averages, whereas naive Top-$K/2$ reduction retains 85.0--96.2\%; the gap is again widest on Code \& Math (e.g., $+13.1$ points on Qwen3-235B-A22B). This result is consistent with the trend on the five main models.

\begin{table*}[tbp]
    \centering
    \small
    \setlength{\tabcolsep}{2.2pt}
    \begin{tabular}{l|ccccc|c|ccccc|c}
    \toprule
    \textbf{Method} & \textbf{MMLU} & \textbf{CMMLU} & \textbf{ARC} & \textbf{WG} & \textbf{PIQA} & \textbf{Know. \& Reas.} & \textbf{HE} & \textbf{HE+} & \textbf{MP} & \textbf{MP+} & \textbf{GSM} & \textbf{Code \& Math} \\
    \midrule
    \multicolumn{13}{c}{\textbf{Qwen3.5-122B-A10B (Top-8 $\rightarrow$ 4)}} \\
    \midrule
    Top-8 \texttt{\footnotesize{(Full K)}} & 88.18 & 88.07 & 72.61 & 72.85 & 82.26 & 80.79 \texttt{\footnotesize{(100\%)}} & 93.90 & 88.41 & 85.98 & 71.43 & 95.98 & 87.14 \texttt{\footnotesize{(100\%)}} \\
    \midrule
    Top-4 \texttt{\footnotesize{(K/2)}} & 85.61 & 86.48 & 69.37 & 66.85 & 80.47 & 77.76 \texttt{\footnotesize{(96.2\%)}} & 90.85 & 85.98 & 84.66 & 68.25 & 76.19 & 81.19 \texttt{\footnotesize{(93.2\%)}} \\
    \textbf{CASE} & 87.88 & 87.83 & 72.25 & 72.69 & 81.18 & \textbf{80.37 \texttt{\footnotesize{(99.5\%)}}} & 93.90 & 89.63 & 84.20 & 67.70 & 95.13 & \textbf{85.91 \texttt{\footnotesize{(98.8\%)}}} \\
    \midrule
    \multicolumn{13}{c}{\textbf{Qwen3-235B-A22B (Top-8 $\rightarrow$ 4)}} \\
    \midrule
    Top-8 \texttt{\footnotesize{(Full K)}} & 86.24 & 88.91 & 73.12 & 81.61 & 82.10 & 82.40 \texttt{\footnotesize{(100\%)}} & 92.07 & 85.98 & 84.92 & 70.63 & 92.42 & 85.20 \texttt{\footnotesize{(100\%)}} \\
    \midrule
    Top-4 \texttt{\footnotesize{(K/2)}} & 81.66 & 85.28 & 65.87 & 73.48 & 78.94 & 77.05 \texttt{\footnotesize{(93.5\%)}} & 79.88 & 76.83 & 70.37 & 59.79 & 75.28 & 72.43 \texttt{\footnotesize{(85.0\%)}} \\
    \textbf{CASE} & 85.25 & 88.21 & 72.39 & 78.72 & 81.74 & \textbf{81.26 \texttt{\footnotesize{(98.6\%)}}} & 92.07 & 87.20 & 85.98 & 72.49 & 89.93 & \textbf{85.53 \texttt{\footnotesize{(100.4\%)}}} \\
    \bottomrule
    \end{tabular}
    \caption{\textbf{Results on two 100B+ MoE models} under the same 50\% budget ($K\!=\!8\rightarrow4$) and ten benchmarks as the main-paper experiments. ``Top-8 \texttt{\footnotesize{(Full K)}}'' is the original model without skipping; ``Top-4 \texttt{\footnotesize{(K/2)}}'' is the naive Top-$K/2$ reduction baseline. Category averages are bolded for CASE.}
    \label{tab:large_results}
\end{table*}

\subsection{Effect of Gate Renormalization}
\label{sec:appendix_renorm}

CASE keeps the router gates $\{g_i\}$ \emph{frozen} and does \emph{not} renormalize them over the retained subset $\mathcal{S}'$. An alternative is to rescale the surviving gates to sum to one, $\tilde g_i = g_i / \sum_{j\in\mathcal{S}'} g_j$, so that the kept experts absorb the probability mass of the skipped ones. Table~\ref{tab:renorm} shows that renormalization substantially reduces accuracy relative to the non-renormalized Top-$K/2$ baseline. On OLMoE the Code \& Math average drops from 18.66 to 0.52 (2.1\% of the full model) and Knowledge \& Reasoning from 54.77 to 34.23; on DeepSeek-MoE-16B the two averages fall to 40.10 (69.9\%) and 1.18 (3.8\%).

\begin{table*}[tbp]
    \centering
    \small
    \setlength{\tabcolsep}{2.2pt}
    \begin{tabular}{l|ccccc|c|ccccc|c}
    \toprule
    \textbf{Method} & \textbf{MMLU} & \textbf{CMMLU} & \textbf{ARC} & \textbf{WG} & \textbf{PIQA} & \textbf{Know. \& Reas.} & \textbf{HE} & \textbf{HE+} & \textbf{MP} & \textbf{MP+} & \textbf{GSM} & \textbf{Code \& Math} \\
    \midrule
    \multicolumn{13}{c}{\textbf{OLMoE-1B-7B-0125 (Top-8 $\rightarrow$ 4)}} \\
    \midrule
    Top-8 \texttt{\footnotesize{(Full K)}} & 55.09 & 34.86 & 55.89 & 72.06 & 78.73 & 59.33 \texttt{\footnotesize{(100\%)}} & 12.20 & 10.98 & 31.48 & 24.34 & 43.29 & 24.46 \texttt{\footnotesize{(100\%)}} \\
    \midrule
    Top-4 \texttt{\footnotesize{(K/2)}} & 50.34 & 31.77 & 49.32 & 65.75 & 76.66 & 54.77 \texttt{\footnotesize{(92.3\%)}} & 10.97 & 7.93 & 24.34 & 19.58 & 30.48 & 18.66 \texttt{\footnotesize{(76.3\%)}} \\
    Top-4 \texttt{\footnotesize{(K/2, renorm)}} & 24.31 & 25.27 & 20.99 & 48.93 & 51.63 & 34.23 \texttt{\footnotesize{(57.7\%)}} & 0.59 & 0.54 & 0.98 & 0.11 & 0.40 & 0.52 \texttt{\footnotesize{(2.1\%)}} \\
    \midrule
    \multicolumn{13}{c}{\textbf{DeepSeek-MoE-16B-base (Top-6 $\rightarrow$ 3)}} \\
    \midrule
    Top-6 \texttt{\footnotesize{(Full K)}} & 43.82 & 41.96 & 48.55 & 74.19 & 78.56 & 57.42 \texttt{\footnotesize{(100\%)}} & 26.22 & 20.73 & 52.91 & 41.80 & 15.01 & 31.33 \texttt{\footnotesize{(100\%)}} \\
    \midrule
    Top-3 \texttt{\footnotesize{(K/2)}} & 39.74 & 38.33 & 46.50 & 72.69 & 78.78 & 55.21 \texttt{\footnotesize{(96.2\%)}} & 23.17 & 18.90 & 48.68 & 39.42 & 11.53 & 28.34 \texttt{\footnotesize{(90.5\%)}} \\
    Top-3 \texttt{\footnotesize{(K/2, renorm)}} & 24.95 & 25.19 & 27.82 & 51.38 & 71.16 & 40.10 \texttt{\footnotesize{(69.9\%)}} & 1.22 & 1.22 & 1.59 & 1.32 & 0.53 & 1.18 \texttt{\footnotesize{(3.8\%)}} \\
    \bottomrule
    \end{tabular}
    \caption{\textbf{Effect of gate renormalization} under the 50\% budget ($K\rightarrow K/2$). ``Top-$K/2$ \texttt{\footnotesize{(K/2)}}'' is the naive reduction with \emph{frozen} gates; ``\texttt{\footnotesize{(K/2, renorm)}}'' additionally renormalizes the surviving gates to sum to one. Percentages are retention relative to the full Top-$K$ model. Renormalization substantially reduces performance, especially on Code \& Math, supporting the use of the original gate scales.}
    \label{tab:renorm}
\end{table*}

\subsection{Multimodal Benchmark Details}
\label{sec:appendix_mm_benchmarks}

The multimodal study in the main paper evaluates CASE on nine vision-language benchmarks that jointly cover perception, OCR, diagram and chart understanding, hallucination robustness, mathematical reasoning, and open-ended integrated capabilities:

\begin{itemize}[leftmargin=1.2em,itemsep=2pt,topsep=2pt]
    \item \textbf{MMStar}~\citep{mmstar}: 1,500 vision-indispensable samples curated to remove questions answerable from text alone, covering six multimodal abilities.
    \item \textbf{MMMU}~\citep{mmmu}: college-level multi-discipline questions spanning six disciplines and 30 subjects, requiring expert-level subject knowledge and deliberate reasoning over heterogeneous image types.
    \item \textbf{HallusionBench}~\citep{hallusionbench}: a diagnostic suite for entangled language hallucination and visual illusion, probing whether a model grounds its answers in the image rather than language priors.
    \item \textbf{AI2D}~\citep{ai2d}: grade-school science diagrams with multiple-choice questions, testing structured diagram parsing and the relations among labeled components.
    \item \textbf{OCRBench}~\citep{ocrbench}: a comprehensive OCR benchmark covering text recognition, scene-text VQA, document VQA, key information extraction, and handwritten expression recognition.
    \item \textbf{MMBench}~\citep{mmbench}: a hierarchical benchmark with a CircularEval protocol that evaluates fine-grained perception and reasoning abilities across 20 dimensions.
    \item \textbf{RealWorldQA}~\citep{realworldqa}: real-world images emphasizing spatial understanding and physical-world reasoning, drawn largely from driving scenes.
    \item \textbf{MM-Vet}~\citep{mmvet}: open-ended questions that require the integration of multiple core capabilities (recognition, OCR, knowledge, language generation, spatial awareness, and math).
    \item \textbf{MathVista (MINI)}~\citep{mathvista}: mathematical reasoning in visual contexts, combining figures, charts, and geometric diagrams with multi-step quantitative reasoning; we use the \texttt{testmini} split.
\end{itemize}

For the open-ended benchmarks (MM-Vet and the free-form questions in MMMU), scoring requires an LLM judge to compare model outputs against reference answers. We use \textbf{Qwen3-VL-235B-A22B-Instruct} as the judge model throughout the multimodal evaluation, applying the default prompt template of each benchmark. The same judge and prompt templates are used across all methods and sparsity settings for consistency.

\subsection{Detailed Multimodal Results}
\label{sec:appendix_mm_results}

Table~\ref{tab:mm_results} reports the per-benchmark accuracy underlying the main paper's radar charts, for both Qwen3.5 scales under two budgets: 50\% activation (Top-8 $\rightarrow$ 4) and 25\% activation (Top-8 $\rightarrow$ 2). For each budget we compare naive Top-$k$ reduction against CASE, and report the average over the nine benchmarks together with its retention relative to the full Top-8 model. At 50\% budget CASE is within $0.4$ points of the full model on both scales (99.6\% / 100.2\% retention), and at 25\% budget it retains 95.4\% / 97.2\%, whereas naive Top-2 reduction retains 57.0\% / 74.8\%. This mirrors the language-only trend in the main paper: the advantage of contribution-aware expert selection widens as the budget tightens.

\begin{table*}[tbp]
    \centering
    \small
    \setlength{\tabcolsep}{2.8pt}
    \begin{tabular}{l|ccccccccc|c}
    \toprule
    \textbf{Method} & \textbf{MMStar} & \textbf{MMMU} & \textbf{HalB} & \textbf{AI2D} & \textbf{OCR} & \textbf{MMB} & \textbf{RWQA} & \textbf{MMVet} & \textbf{MathV} & \textbf{Average} \\
    \midrule
    \multicolumn{11}{c}{\textbf{Qwen3.5-35B-A3B (Top-8 $\rightarrow$ 4 / 2)}} \\
    \midrule
    Top-8 \texttt{\footnotesize{(Full K)}} & 73.27 & 69.78 & 62.41 & 89.70 & 89.80 & 89.09 & 78.04 & 83.99 & 81.30 & 79.71 \texttt{\footnotesize{(100\%)}} \\
    \midrule
    Top-4 \texttt{\footnotesize{(K/2)}} & 63.40 & 67.56 & 59.28 & 88.08 & 85.90 & 86.22 & 74.38 & 78.26 & 79.20 & 75.81 \texttt{\footnotesize{(95.1\%)}} \\
    \textbf{CASE} & 73.67 & 69.22 & 61.32 & 89.60 & 89.40 & 88.62 & 79.22 & 82.61 & 81.20 & \textbf{79.43 \texttt{\footnotesize{(99.6\%)}}} \\
    \midrule
    Top-2 \texttt{\footnotesize{(K/4)}} & 44.73 & 44.22 & 32.40 & 67.10 & 44.30 & 33.59 & 55.42 & 37.39 & 50.10 & 45.47 \texttt{\footnotesize{(57.0\%)}} \\
    \textbf{CASE} & 70.53 & 66.11 & 56.35 & 88.44 & 88.90 & 85.29 & 74.12 & 79.54 & 75.20 & \textbf{76.05 \texttt{\footnotesize{(95.4\%)}}} \\
    \midrule
    \multicolumn{11}{c}{\textbf{Qwen3.5-122B-A10B (Top-8 $\rightarrow$ 4 / 2)}} \\
    \midrule
    Top-8 \texttt{\footnotesize{(Full K)}} & 75.47 & 70.89 & 62.60 & 90.38 & 91.30 & 89.55 & 81.05 & 82.75 & 82.50 & 80.72 \texttt{\footnotesize{(100\%)}} \\
    \midrule
    Top-4 \texttt{\footnotesize{(K/2)}} & 74.60 & 69.78 & 57.92 & 89.48 & 88.60 & 87.23 & 79.48 & 82.25 & 80.50 & 78.87 \texttt{\footnotesize{(97.7\%)}} \\
    \textbf{CASE} & 75.33 & 70.89 & 62.45 & 90.19 & 91.40 & 89.24 & 81.57 & 84.40 & 82.40 & \textbf{80.87 \texttt{\footnotesize{(100.2\%)}}} \\
    \midrule
    Top-2 \texttt{\footnotesize{(K/4)}} & 59.67 & 55.00 & 41.13 & 81.35 & 61.30 & 64.16 & 63.14 & 55.55 & 61.80 & 60.34 \texttt{\footnotesize{(74.8\%)}} \\
    \textbf{CASE} & 73.60 & 69.33 & 56.04 & 89.57 & 90.20 & 87.07 & 78.95 & 82.61 & 78.60 & \textbf{78.44 \texttt{\footnotesize{(97.2\%)}}} \\
    \bottomrule
    \end{tabular}
    \caption{\textbf{Multimodal results on Qwen3.5 models} across nine vision-language benchmarks. ``Top-8 \texttt{\footnotesize{(Full K)}}'' is the original model without skipping; ``\texttt{\footnotesize{(K/2)}}'' and ``\texttt{\footnotesize{(K/4)}}'' denote the 50\% and 25\% activation budgets. Column headers abbreviate HallusionBench (HalB), OCRBench (OCR), MMBench (MMB), RealWorldQA (RWQA), MM-Vet (MMVet), and MathVista-MINI (MathV). The Average column includes retention relative to the full model.}
    \label{tab:mm_results}
\end{table*}

\subsection{Conditional Approximation Guarantees}
\label{sec:appendix_guarantees}

CASE is obtained through three successive replacements: the downstream task
loss is represented by a layer-output distortion, the joint subset objective is
replaced by separable marginal scores, and the exact marginal scores are
estimated with a diagonal output-sensitivity matrix and sparse outlier-channel
activations. We state below conditions under which each replacement is
controlled. These guarantees are expressed through quantities that can be
estimated offline on held-out tokens.

\paragraph{From layer distortion to downstream loss.}
Fix a layer and let
$\ell_l(\mathbf{y})=\mathcal{L}(\Phi_l(\mathbf{y}))$ denote the scalar loss
obtained by applying the remaining network $\Phi_l$ to that layer's output.
For a skipped set $\mathcal{D}$, define
$\Delta\mathbf{y}=-\sum_{i\in\mathcal{D}}\mathbf{v}_i$, so that
$\|\Delta\mathbf{y}\|_2^2=\delta(\mathcal{D})$ by
the main paper's distortion objective. If $\ell_l$ has $\beta_l$-Lipschitz gradient on the
segment between $\mathbf{y}$ and $\mathbf{y}+\Delta\mathbf{y}$ and
$\|\nabla\ell_l(\mathbf{y})\|_2\le G_l$, the descent lemma gives
\begin{equation}
\left|\ell_l(\mathbf{y}+\Delta\mathbf{y})-\ell_l(\mathbf{y})\right|
\le
G_l\sqrt{\delta(\mathcal{D})}
+\frac{\beta_l}{2}\delta(\mathcal{D}).
\label{eq:loss_distortion_bound}
\end{equation}
Thus minimizing $\delta(\mathcal{D})$ minimizes a monotone local upper bound on
the loss change under standard smoothness conditions, providing the theoretical
basis for layer distortion as the selection objective.

\paragraph{Marginal relaxation of the joint subset objective.}
Let $m=K-K'$ be the number of skipped experts and define the separable part
\begin{equation}
q(\mathcal{D})=\sum_{i\in\mathcal{D}}\|\mathbf{v}_i\|_2^2
\end{equation}
and the maximum normalized cross-expert coherence
\begin{equation}
\mu=\max_{i\ne j}
\frac{|\langle\mathbf{v}_i,\mathbf{v}_j\rangle|}
{\|\mathbf{v}_i\|_2\|\mathbf{v}_j\|_2},
\qquad
\rho_m=(m-1)\mu,
\label{eq:coherence}
\end{equation}
where zero-norm contributions may be omitted from the maximum.

\noindent\textbf{Proposition 1 (conditional approximation of the joint
objective).}
For every $\mathcal{D}$ with $|\mathcal{D}|=m$,
\begin{equation}
(1-\rho_m)q(\mathcal{D})
\le \delta(\mathcal{D})
\le (1+\rho_m)q(\mathcal{D}).
\label{eq:joint_marginal_bound}
\end{equation}
Let $\widehat{\mathcal{D}}$ minimize $q$ and let
$\mathcal{D}^{\star}$ minimize the joint distortion $\delta$. If
$\rho_m<1$, then
\begin{equation}
\delta(\widehat{\mathcal{D}})
\le
\frac{1+\rho_m}{1-\rho_m}
\delta(\mathcal{D}^{\star}).
\label{eq:marginal_approx_factor}
\end{equation}

\noindent\emph{Proof.}
Expanding the main paper's binary quadratic objective and applying the definition of $\mu$,
\begin{align}
\left|\delta(\mathcal{D})-q(\mathcal{D})\right|
&\le
2\mu\sum_{\substack{i<j\\i,j\in\mathcal{D}}}
\|\mathbf{v}_i\|_2\|\mathbf{v}_j\|_2 \nonumber\\
&\le
\mu(m-1)\sum_{i\in\mathcal{D}}\|\mathbf{v}_i\|_2^2
=\rho_m q(\mathcal{D}),
\end{align}
where the second inequality follows from
$(\sum_i a_i)^2\le m\sum_i a_i^2$. This proves
Eq.~\eqref{eq:joint_marginal_bound}. Since
$q(\widehat{\mathcal{D}})\le q(\mathcal{D}^{\star})$, applying the upper
and lower bounds to the two sets gives
Eq.~\eqref{eq:marginal_approx_factor}. \hfill$\square$

The condition $\rho_m<1$ provides a sufficient approximation guarantee.
Section~\ref{sec:appendix_fidelity} complements this bound by enumerating the
joint objective offline and directly measuring the realized selection gap.

\paragraph{Error of the deployable saliency estimator.}
Write the exact output-sensitivity matrix as
$\mathbf{H}_i=\mathbf{D}_i+\mathbf{R}_i$, where
$\mathbf{D}_i=\operatorname{diag}(\mathbf{H}_i)$ and $\mathbf{R}_i$ contains
the off-diagonal residual. For the exact marginal score, the diagonal score,
and the deployed CASE score, respectively, define
\begin{equation}
\begin{aligned}
a_i &=
g_i^2\mathbf{h}_i\mathbf{H}_i\mathbf{h}_i^\top,\\
\widetilde a_i &=
g_i^2\mathbf{h}_i\mathbf{D}_i\mathbf{h}_i^\top,\\
\widehat a_i &=
g_i^2\widehat{\mathbf{h}}_i
\mathbf{D}_i\widehat{\mathbf{h}}_i^\top .
\end{aligned}
\label{eq:score_chain}
\end{equation}
The diagonal approximation has the deterministic error bound
\begin{equation}
|a_i-\widetilde a_i|
\le
g_i^2\|\mathbf{R}_i\|_2\|\mathbf{h}_i\|_2^2
\;=:\;\epsilon_i^{\mathrm{diag}}.
\label{eq:diagonal_error_bound}
\end{equation}

To bound the outlier approximation, let
$\mathbf{z}_{g,i}=\mathbf{x}\mathbf{W}^{(i)}_g$ and
$\widehat{\mathbf{z}}_{g,i}
=\mathbf{x}_{\Omega}\mathbf{W}^{(i)}_g[\Omega,:]$, and define
$\mathbf{z}_{u,i}$ and $\widehat{\mathbf{z}}_{u,i}$ analogously. If
$\sigma$ is $L_{\sigma}$-Lipschitz on the relevant pre-activation range,
\begin{align}
\|\mathbf{h}_i-\widehat{\mathbf{h}}_i\|_2
&\le
L_{\sigma}
\|\mathbf{z}_{g,i}-\widehat{\mathbf{z}}_{g,i}\|_2
\|\mathbf{z}_{u,i}\|_{\infty}
\nonumber\\
&\quad+
\|\sigma(\widehat{\mathbf{z}}_{g,i})\|_{\infty}
\|\mathbf{z}_{u,i}-\widehat{\mathbf{z}}_{u,i}\|_2,
\label{eq:glu_error_bound}
\end{align}
where, for $p\in\{g,u\}$,
\begin{equation}
\|\mathbf{z}_{p,i}-\widehat{\mathbf{z}}_{p,i}\|_2
\le
\|\mathbf{x}_{\bar{\Omega}}\|_2
\|\mathbf{W}^{(i)}_p[\bar{\Omega},:]\|_2.
\label{eq:omitted_channel_bound}
\end{equation}
Consequently,
\begin{equation}
|\widetilde a_i-\widehat a_i|
\le
g_i^2\|\mathbf{D}_i\|_2
\big(\|\mathbf{h}_i\|_2+\|\widehat{\mathbf{h}}_i\|_2\big)
\|\mathbf{h}_i-\widehat{\mathbf{h}}_i\|_2
\;=:\;\epsilon_i^{\mathrm{out}},
\label{eq:outlier_score_bound}
\end{equation}
and hence
$|a_i-\widehat a_i|
\le\epsilon_i^{\mathrm{diag}}+\epsilon_i^{\mathrm{out}}
=:\epsilon_i$.

\noindent\textbf{Proposition 2 (Top-$K'$ selection stability).}
Let $\mathcal{S}^{\star}$ contain the $K'$ largest exact marginal scores
$a_i$. If
\begin{equation}
a_i-a_j>\epsilon_i+\epsilon_j,
\qquad
\forall i\in\mathcal{S}^{\star},\;
j\in\mathcal{S}\setminus\mathcal{S}^{\star},
\label{eq:ranking_margin}
\end{equation}
then ranking by $\widehat a_i$ returns exactly
$\mathcal{S}^{\star}$. In particular, when $\epsilon_i\le\epsilon$ for all
$i$, it is sufficient that the exact boundary gap satisfy
$a_{(K')}-a_{(K'+1)}>2\epsilon$.

\noindent\emph{Proof.}
For every exact keep--skip pair,
$\widehat a_i\ge a_i-\epsilon_i
>a_j+\epsilon_j\ge\widehat a_j$; therefore no pair can cross the
Top-$K'$ boundary. \hfill$\square$

Together, Eqs.~\eqref{eq:loss_distortion_bound},
\eqref{eq:marginal_approx_factor}, and~\eqref{eq:ranking_margin} give a
testable approximation chain: small cross-expert interference makes marginal
selection close to the joint distortion oracle, while estimator errors below
the saliency boundary margin preserve that marginal selection. The next two
sections examine the matrix structure underlying
$\epsilon_i^{\mathrm{diag}}$ and the realized selection fidelity of each
approximation stage.

\subsection{Empirical Structure of the Output-Sensitivity Matrix}
\label{sec:analysis}

The preceding bounds identify the off-diagonal residual $\mathbf{R}_i$ and
the saliency boundary margin as the quantities that govern whether the
diagonal approximation preserves the selected experts. We examine the
structure of the output-sensitivity Gram matrix
$\mathbf{H}_i=\mathbf{W}^{(i)}_d(\mathbf{W}^{(i)}_d)^\top$.

\begin{figure*}[htb]
    \centering
    \includegraphics[width=\linewidth]{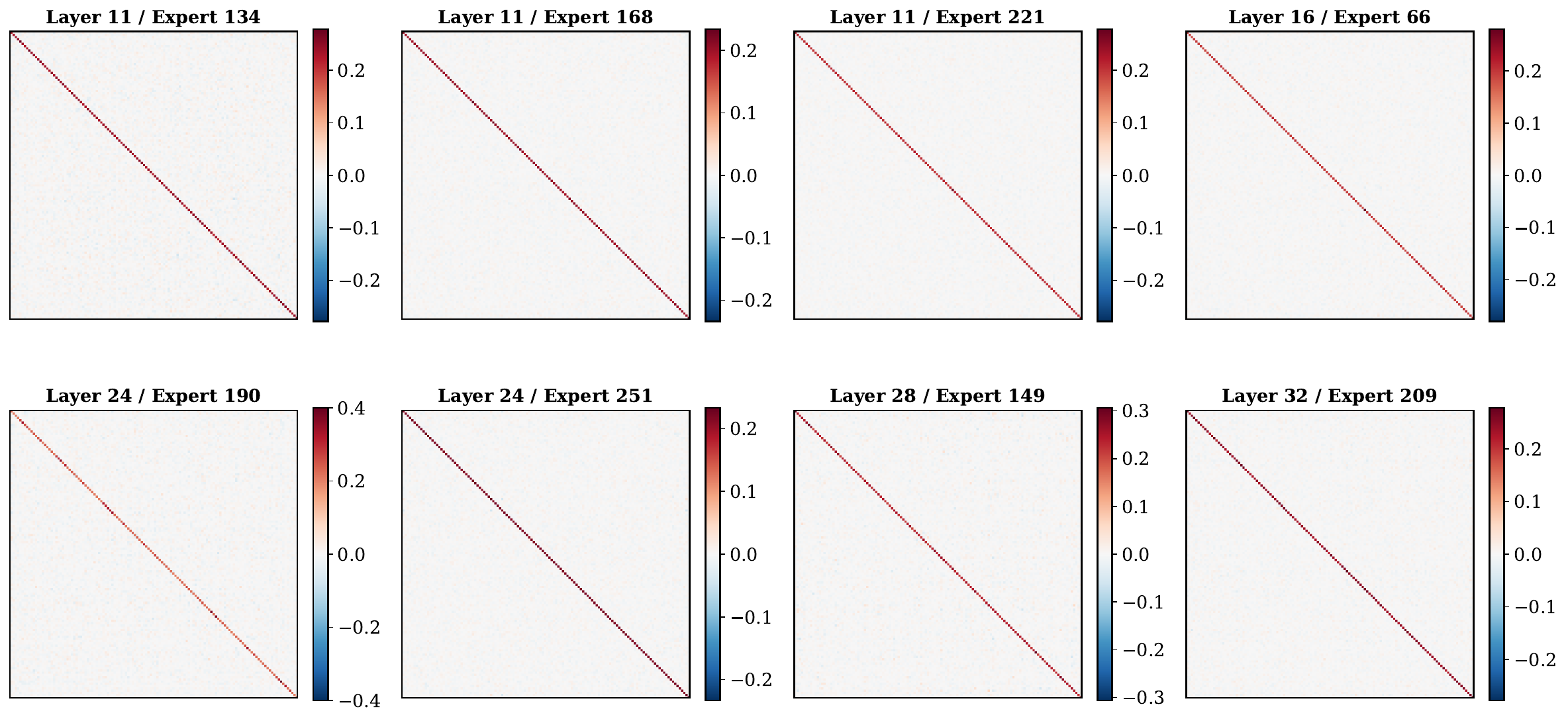}
    \caption{Heatmaps of the output-sensitivity Gram matrix $\mathbf{H}_i=\mathbf{W}^{(i)}_{d}(\mathbf{W}^{(i)}_{d})^{\!\top}$ for eight randomly sampled experts across representative layers. Energy is visibly concentrated on the diagonal, while the off-diagonal cross terms are individually small and diffuse rather than organized into low-rank structure. This structure supports the diagonal surrogate whose ranking behavior is evaluated in Figure~\ref{fig:selection_fidelity}.}
    \label{fig:offdiag_heatmaps}
\end{figure*}

\paragraph{The diagonal is the dominant component.} The diagonal comprises only $d_f$ of the $d_f^2$ entries of $\mathbf{H}_i$, yet the squared Frobenius energy of $\mathbf{H}_i$ concentrates there: the diagonal entries are large while the off-diagonal cross terms are individually small, so the diagonal carries the bulk of the matrix energy. Figure~\ref{fig:offdiag_heatmaps} visualizes $\mathbf{H}_i$ for eight randomly sampled experts across representative layers; energy is visibly concentrated on the diagonal, while the remaining weight is spread thinly and shows no coherent low-rank block. Together with the keep--skip margin condition in Eq.~\eqref{eq:ranking_margin}, this structure supports the diagonal surrogate and its ranking stability.

\paragraph{Connection to ranking stability.} The diagonal
$r_{i,j}^2$ is the exact per-neuron output sensitivity that reweights the
activation magnitude in the main paper's closed-form score. CASE requires only the induced
ordering, not exact score values. A nonzero residual does not alter the
selected set when its score perturbation satisfies Eq.~\eqref{eq:ranking_margin}; the
oracle analysis in the next section measures the resulting selection
agreement directly. Retaining the diagonal yields an $O(d_f)$, fully
precomputable estimator, whereas evaluating the full quadratic form costs
$O(d_f^2)$ per expert.

\subsection{Selection Fidelity to the Oracle}
\label{sec:appendix_fidelity}

\begin{figure*}[t]
    \centering
    \begin{minipage}{0.48\linewidth}
        \centering
        \includegraphics[width=\linewidth]{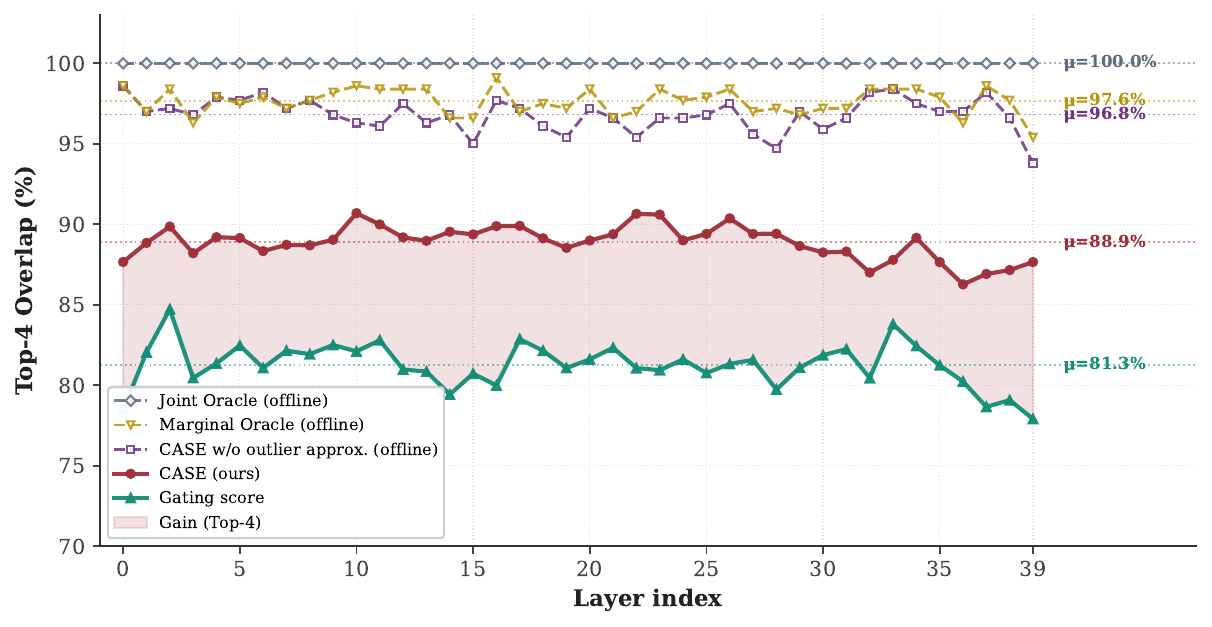}\\
        {\small (a) Top-4 overlap with the joint oracle}
    \end{minipage}
    \hfill
    \begin{minipage}{0.48\linewidth}
        \centering
        \includegraphics[width=\linewidth]{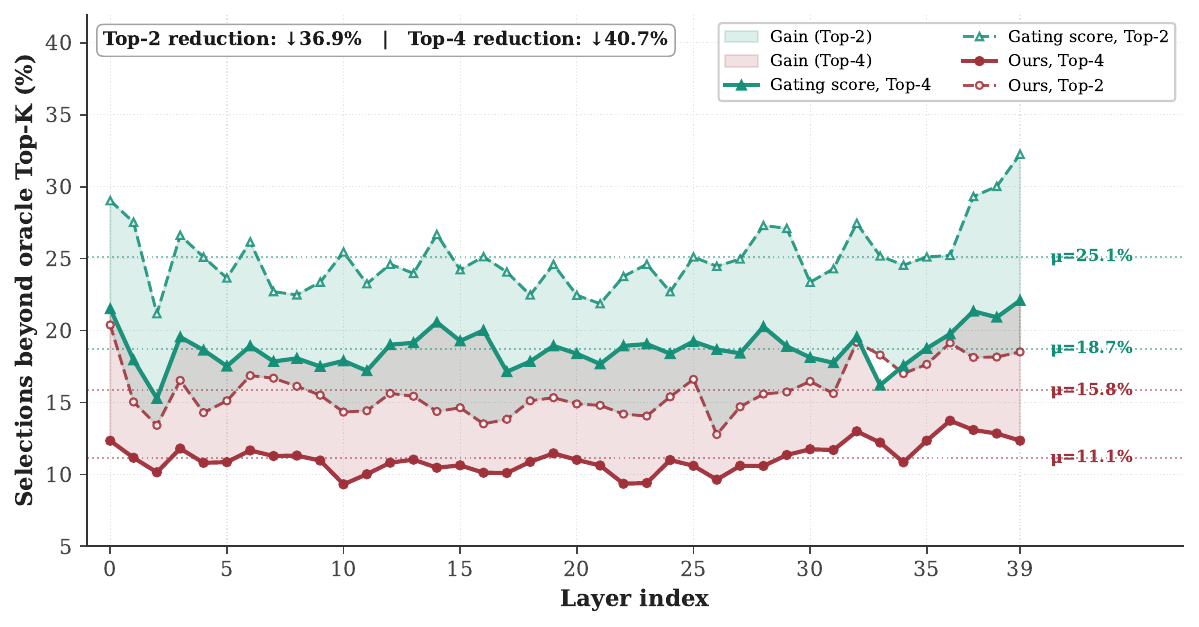}\\
        {\small (b) Selections beyond the oracle set}
    \end{minipage}
    \caption{\textbf{Selection fidelity to the exact oracle on Qwen3.5-35B-A3B}, per layer. \textbf{(a)}~Top-4 overlap with the joint oracle (higher is better): the marginal oracle ($97.6\%$), diagonal surrogate ($96.8\%$), and deployable CASE ($88.8\%$), all above the gating score ($81.3\%$). \textbf{(b)}~The same comparison as a misselection rate (fraction of kept experts outside the oracle set, lower is better) at Top-4 and Top-2, removing the $K'/K$ chance floor: CASE selects a wrong expert $40.7\%$ less often than gating at Top-4 and $36.9\%$ less often at Top-2.}
    \label{fig:selection_fidelity}
\end{figure*}

We measure how often CASE selects the same experts as an exact oracle on Qwen3.5-35B-A3B. Against the per-token joint oracle $\mathcal{S}'^{\star}=\arg\min_{|\mathcal{S}'|=K'}\lVert\mathbf{y}-\mathbf{y}_{\mathcal{S}'}\rVert_2$, the exact minimizer of the main paper's distortion objective obtained offline by enumerating all $\binom{K}{K'}$ subsets, we report the per-layer overlap $|\mathcal{S}'\cap\mathcal{S}'^{\star}|/K'$, averaged over tokens. Since keeping $K'$ of $K$ experts at random already scores $K'/K$, the informative quantity is how much of the gap to the oracle a method recovers. Figure~\ref{fig:selection_fidelity}(a) shows the approximation chain. The \textbf{marginal oracle}, which ranks by the exact per-expert norm $\lVert\mathbf{v}_i\rVert_2$ (the separable relaxation that drops all cross terms), overlaps the joint oracle by $97.6\%$: discarding the interference term of the main paper's binary quadratic objective changes fewer than one selection in 40, indicating high ordering fidelity in this setting. The \textbf{diagonal} surrogate (CASE w/o outlier approx.) reduces overlap by a further $0.8$ points to $96.8\%$, consistent with the empirical structure of $\mathbf{H}_i$ in Section~\ref{sec:analysis}. The deployable \textbf{outlier-channel} estimator reaches $88.8\%$. Relative to the marginal oracle's $97.6\%$ ceiling, CASE recovers $7.5$ of the $16.3$-point gap between gating and that ceiling, at an estimated 2\% projection-level overhead.

Expressed as a misselection rate (Figure~\ref{fig:selection_fidelity}(b), the fraction of kept experts outside the oracle set, which removes the $K'/K$ floor), CASE reduces gating's error from $18.7\%$ to $11.1\%$ at Top-4 (a $\mathbf{40.7\%}$ relative reduction) and from $25.1\%$ to $15.8\%$ at Top-2 ($\mathbf{36.9\%}$). CASE improves on gating at every layer, with the gap generally widening with depth. Because differing experts can have similar marginal scores, CASE maintains low layer distortion and near-full-model accuracy even when its selected set is not identical to the oracle set. The oracle variants serve as offline diagnostics for the per-layer distortion objective.

\subsection{Fused Triton Kernel for Sparse Saliency Estimation}
\label{sec:triton}

The main paper's estimator evaluates every routed expert's gate/up projection on only the shared outlier support $\Omega$ ($\tau=|\Omega|\!\ll\!d$). Turning this FLOP saving into a wall-clock gain requires a kernel that (i)~\emph{skips} the $d-\tau$ zero channels rather than masking them, and (ii)~amortizes the shared support across the $K$ expert replicas of a token. A dense masked matmul still streams the full hidden dimension and yields no speedup, so we implement a custom fused Triton kernel.

\paragraph{Layout and grouping.} We flatten the batch into $S=B\cdot K$ rows, each pairing one token replica with its routed expert's weight $\mathbf{A}$ (a \emph{batched-A}, grouped sparse-$K$ BMM). Since the $K$ replicas of a token share the same outlier support, the nonzero channel indices are stored once per token (\texttt{GROUP\_SIZE}$=K$) and reused across its $K$ rows, cutting index traffic and enabling coalesced loads. Each program instance accumulates an output tile by looping over only the $\tau$ shared indices (Listing~\ref{lst:triton}), giving $O(\tau d_f)$ work per expert instead of $O(d\,d_f)$.

\begin{lstlisting}[
  language=Python,
  caption={Core of the fused batched-A, grouped sparse-$K$ kernel. The inner loop ranges over only the $\tau$ shared outlier indices, so the $d-\tau$ zero channels are never touched; the group index \texttt{g} lets the $K$ expert replicas of a token reuse one stored support.},
  label={lst:triton},
  captionpos=b
]
@triton.jit
def sparse_k_bmm_kernel(
    a_t_ptr, b_ptr, c_ptr, k_idx_ptr, k_cnt_ptr,
    stride_sa, stride_sk, stride_sm,   # a_t: (S, K_dim, M)
    stride_sb, stride_sk2, stride_sn,  # b:   (S, K_dim, N)
    stride_sc, stride_sm2, stride_sn2, # c:   (S, M, N)
    stride_kg, S, M, N, K_dim,
    GROUP_SIZE: tl.constexpr,          # = top_k (shared support)
    BLOCK_M: tl.constexpr, BLOCK_N: tl.constexpr):
  pid = tl.program_id(0)
  npm, npn = tl.cdiv(M, BLOCK_M), tl.cdiv(N, BLOCK_N)
  pid_b = pid // (npm * npn)
  pid_m = (pid % (npm * npn)) // npn
  pid_n = (pid % (npm * npn)) %  npn
  offs_m = pid_m * BLOCK_M + tl.arange(0, BLOCK_M)
  offs_n = pid_n * BLOCK_N + tl.arange(0, BLOCK_N)
  # K replicas of one token share the same outlier support
  g = pid_b // GROUP_SIZE
  a_ptrs = a_t_ptr + pid_b*stride_sa + offs_m[:,None]*stride_sm
  b_ptrs = b_ptr   + pid_b*stride_sb + offs_n[None,:]*stride_sn
  k_ptrs = k_idx_ptr + g*stride_kg
  nnz = tl.load(k_cnt_ptr + g)          # tau nonzeros
  acc = tl.zeros((BLOCK_M, BLOCK_N), tl.float32)
  for i in range(0, nnz):               # loop over tau, not d
    k = tl.load(k_ptrs + i)
    a = tl.load(a_ptrs + k*stride_sk, mask=offs_m[:,None]<M, other=0.)
    b = tl.load(b_ptrs + k*stride_sk2, mask=offs_n[None,:]<N, other=0.)
    acc += a.to(tl.float32) * b.to(tl.float32)
  c_ptrs = c_ptr + pid_b*stride_sc + \
           offs_m[:,None]*stride_sm2 + offs_n[None,:]*stride_sn2
  m = (offs_m[:,None]<M) & (offs_n[None,:]<N)
  tl.store(c_ptrs, acc.to(c_ptr.dtype.element_ty), mask=m)
\end{lstlisting}

\clearpage
\section{Additional Analyses}
\label{supp-sec:additional_analysis}
\setcounter{table}{0}
\renewcommand{\thetable}{B.\arabic{table}}
\setcounter{figure}{0}
\renewcommand{\thefigure}{B.\arabic{figure}}

\paragraph{Empirical conditions and oracle fidelity.}
We audit the sufficient conditions in Section~\ref{sec:appendix_guarantees} on Qwen3.5-35B-A3B over the complete ten-benchmark evaluation corpus, comprising approximately 16K examples and 15M tokens. The audit evaluates every token--layer instance: the normalized cross-expert coherence condition $\rho_m<1$ holds for $98.5\%$ of instances, while the sufficient keep--skip margin condition in Eq.~\eqref{eq:ranking_margin} holds for $42.5\%$ (Table~\ref{tab:condition_audit}). These are sufficient rather than necessary conditions, so failure of the test does not imply an incorrect ranking.

\begin{table}[H]
    \centering
    \small
    \setlength{\tabcolsep}{6pt}
    \begin{tabular}{l|c}
        \toprule
        \textbf{Sufficient condition} & \textbf{Satisfied token--layers} \\
        \midrule
        Cross-expert coherence, $\rho_m<1$ & $98.5\%$ \\
        Keep--skip margin, Eq.~\eqref{eq:ranking_margin} & $42.5\%$ \\
        \bottomrule
    \end{tabular}
    \caption{Corpus-wide audit of the sufficient conditions on Qwen3.5-35B-A3B.}
    \label{tab:condition_audit}
\end{table}

Selection fidelity to the joint oracle is reported in
Section~\ref{sec:appendix_fidelity} and Figure~\ref{fig:selection_fidelity}.

\paragraph{Final-logit fidelity.}
Selection agreement is a strict diagnostic because two expert subsets can induce similar downstream predictions. We therefore also measure the KL divergence between each method's final logits and those of Full Top-8 on held-out Qwen3.5 examples. CASE attains the lowest divergence (Table~\ref{tab:final_logit_kl}), consistent with its stronger preservation of model outputs.

\begin{table}[H]
    \centering
    \small
    \setlength{\tabcolsep}{8pt}
    \begin{tabular}{l|c}
        \toprule
        \textbf{Method} & \textbf{Final-logit KL $\downarrow$} \\
        \midrule
        \textbf{CASE} & \textbf{0.0924} \\
        NAEE & 0.1107 \\
        Top-4 & 0.1561 \\
        MoDes & 0.1728 \\
        \bottomrule
    \end{tabular}
    \caption{Final-logit fidelity relative to Full Top-8 on held-out Qwen3.5 examples.}
    \label{tab:final_logit_kl}
\end{table}

\paragraph{Calibration-free adaptive expert budget.}
The main experiments use a fixed $K'=K/2$ to isolate ranking quality under identical per-token computation. CASE can also support adaptive allocation without calibration data. During prefill, we normalize the token--expert CASE scores, retain the global Top-$50\%$, and use the corresponding cutoff as the initial threshold. During decoding, newly observed scores update the running statistics and threshold online. This procedure preserves the same mean expert count as fixed CASE while improving the ten-benchmark average from $82.80$ to $83.00$ (Table~\ref{tab:adaptive_budget}). Adaptive allocation is thus orthogonal to the contribution-aware ranking criterion.

\begin{table}[H]
    \centering
    \small
    \setlength{\tabcolsep}{7pt}
    \begin{tabular}{l|cc}
        \toprule
        \textbf{Method} & \textbf{Mean experts} & \textbf{Ten-benchmark avg. $\uparrow$} \\
        \midrule
        Fixed CASE & 4.00 & 82.80 \\
        Adaptive CASE & 4.00 & \textbf{83.00} \\
        \bottomrule
    \end{tabular}
    \caption{Fixed and calibration-free adaptive CASE on Qwen3.5-35B-A3B at the same mean expert budget.}
    \label{tab:adaptive_budget}
\end{table}

\begin{figure}[H]
    \centering
    \includegraphics[width=0.58\linewidth]{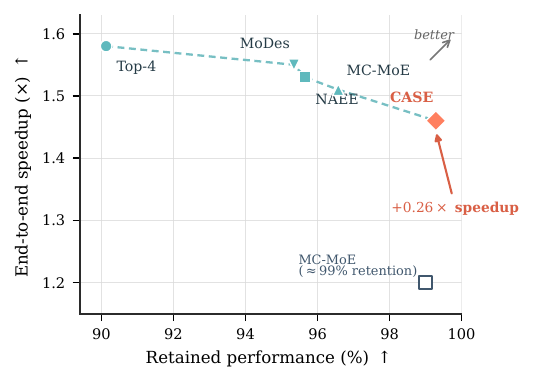}
    \caption{Accuracy--throughput comparison on Qwen3-30B-A3B. Filled
    markers use the same $K'=4$ budget, and the open square denotes MC-MoE
    configured to approximately match CASE's retained performance. CASE
    retains $99.29\%$ of Full Top-8 performance at $1.46\times$ speedup; the
    accuracy-matched MC-MoE operating point reaches $1.20\times$.}
    \label{fig:accuracy_throughput}
\end{figure}

\paragraph{Accuracy--throughput comparison.}
Table~\ref{tab:accuracy_throughput} and Figure~\ref{fig:accuracy_throughput} compare methods on Qwen3-30B-A3B at the same $K'=4$ expert budget. Retained performance is the ten-benchmark average divided by the Full Top-8 average, both computed from Table~\ref{tab:all_results}. At fixed $K'=4$, CASE retains $99.29\%$ of Full Top-8 performance at a $1.46\times$ end-to-end speedup, while the faster selectors retain less performance. At approximately $99\%$ retention, MC-MoE uses a less sparse operating point and reaches $1.20\times$.

\begin{table}[H]
    \centering
    \small
    \setlength{\tabcolsep}{5pt}
    \begin{tabular}{l|ccc}
        \toprule
        \textbf{Method} & \textbf{Ten-bench. avg.} & \textbf{Retention $\uparrow$} & \textbf{Speedup $\uparrow$} \\
        \midrule
        Top-4 & 73.19 & $90.13\%$ & $1.58\times$ \\
        MoDes & 77.43 & $95.34\%$ & $1.55\times$ \\
        NAEE & 77.68 & $95.65\%$ & $1.53\times$ \\
        MC-MoE & 78.43 & $96.58\%$ & $1.51\times$ \\
        CASE & \textbf{80.63} & \textbf{$99.29\%$} & $1.46\times$ \\
        \bottomrule
    \end{tabular}
    \caption{Fixed-$K'=4$ accuracy--throughput comparison on Qwen3-30B-A3B. The Full Top-8 ten-benchmark average is 81.21.}
    \label{tab:accuracy_throughput}
\end{table}

All throughput measurements use Qwen3-30B-A3B on NVIDIA A100-80GB GPUs with input length 4096, output length 256, and batch sizes 1--16. We report generated tokens per second, using the wall-clock time of the complete request; hence timing includes both prefill and autoregressive decoding. Prefill accounts for only $1.5\%$--$12.3\%$ of end-to-end time over these batch sizes. Each speedup is the method's end-to-end token throughput divided by that of Full Top-8 under the same setting and includes score estimation, ranking, kernel launches, and all other measured serving overheads.

\paragraph{Gate-mass control.}
Gate-only ranking retains more router probability mass than CASE (Table~\ref{tab:gate_mass}), yet its ten-benchmark average on Qwen3-30B-A3B is $73.19$ rather than CASE's $80.63$. CASE's gain therefore cannot be explained by retaining more gate mass; its output-aware score identifies experts whose contribution is not captured by router magnitude alone.

\begin{table}[H]
    \centering
    \small
    \setlength{\tabcolsep}{9pt}
    \begin{tabular}{l|c}
        \toprule
        \textbf{Method} & \textbf{Retained gate mass} \\
        \midrule
        Gate-only & 0.579 \\
        CASE & 0.547 \\
        \bottomrule
    \end{tabular}
    \caption{Retained router mass at the same Top-4 expert budget.}
    \label{tab:gate_mass}
\end{table}

\paragraph{Boundary failure mode.}
The largest drop in oracle overlap along the approximation chain occurs between the diagonal surrogate ($96.8\%$) and the outlier-channel estimator ($88.8\%$). This pattern identifies near-boundary reversals caused by incomplete activation support as the dominant observed failure mechanism: when two experts have similar diagonal scores, an expert whose important activation lies outside the selected Top-64 channels can be underestimated and exchanged with the adjacent expert. The analysis concerns expert selection and does not assume that the final prediction remains unchanged.

\paragraph{Limitations.}
Our primary experiments use the fixed budget $K'=K/2$, and the combinatorial joint subset objective is approximated by separable marginal ranking. The diagonal approximation relies on empirical coherence and margin conditions that need not hold at every token--layer. Likewise, the outlier-channel assumption can mis-rank near-boundary experts when relevant activation is not concentrated in the selected channels. The current implementation targets GLU/SwiGLU experts; shared or always-on experts, expert-parallel serving, and quantized deployment stacks require further validation.

\end{document}